\documentclass[11pt]{article}
\usepackage[no-math]{fontspec}
\usepackage[a4paper,margin=2.4cm]{geometry}
\usepackage{amsmath,amssymb,amsthm,bm}
\usepackage{graphicx}
\usepackage{booktabs,array,longtable,tabularx}
\usepackage{algorithm,algpseudocode}
\usepackage{flafter,placeins}
\PassOptionsToPackage{hyphens}{url}
\usepackage[hidelinks]{hyperref}
\usepackage{url}
\newtheorem{proposition}{Proposition}
\newtheorem{assumption}{Assumption}

\newcommand{\best}[1]{\textbf{#1}}
\hypersetup{pdfauthor={Long Wang},pdftitle={From Sparse Physical Labels to Dense Latent Distance Geometry: Calibrating JEPA with Internal Relation Sources}}
\title{From Sparse Physical Labels to Dense Latent Distance Geometry:\\Calibrating JEPA with Internal Relation Sources}
\author{Long Wang\\
  {\small\href{mailto:alueas@126.com}{\texttt{alueas@126.com}}}\\
  {\small\href{https://orcid.org/0009-0006-8371-1562}{ORCID: 0009-0006-8371-1562}}}
\date{}
\begin{document}
\maketitle

\begin{abstract}
Joint-embedding predictive architectures (JEPAs) avoid representational collapse through statistical regularization, but a non-collapsed latent space need not obey physical distance geometry: encoders pretrained with different random seeds can achieve similar probe accuracy on physical variables while differing sharply in how latent Euclidean distance reflects physical proximity. We study post-hoc metric calibration when the encoder is completely frozen and only $1\%$--$5\%$ of training frames carry physical labels. Direct distance supervision on a handful of labeled pairs faces a dimensional bottleneck: $L$ anchor frames span at most an $(L-1)$-dimensional feature displacement subspace, leaving metric behavior in high-dimensional directions unconstrained. We propose \emph{internal relation source construction}: train nonlinear relation teachers on physical distances of labeled pairs, generate dense pseudo-distances on training pairs whose endpoints are both unlabeled, and train a zero-initialized linear residual map jointly with labeled ground-truth anchoring. Paired tests over 10 random seeds on LeWorldModel's PushT and TwoRoom environments show that, under one fixed hyperparameter setting, our method attains test distance Spearman correlations of $0.8098$, $0.8292$, and $0.8408$ at PushT $1\%$, $2\%$, and $5\%$ label budgets (versus $0.7575$, $0.7946$, and $0.8259$ for same-regularization pure supervision), and $0.3907$ and $0.5975$ at TwoRoom $1\%$ and $5\%$ (versus $0.2772$ and $0.5953$). On the main backbone its mean strictly exceeds the best of a three-level pure-supervision regularization grid in four of five dataset--budget combinations (paired-significant at PushT $2\%$ and $5\%$, $p<0.01$) and ties the grid best on TwoRoom $1\%$. Across three independent LeWM pretraining seeds ($3072$, $3073$, $3074$), mean correlations exceed both external-source mean distillation and external-source consensus filtering in all $15$ combinations. Mechanistically, internal source construction expands supervision coverage from the anchor subspace to the full feature space: the nonlinear teachers correlate at only about $0.40$ when applied directly to test pairs, whereas linear students projected onto a global Mahalanobis metric reach $0.81$--$0.85$, indicating that linear metric projection filters out non-metric extrapolation residuals. Matching student capacity to teacher pool fidelity explains when low-capacity linear students prevail. Stacking quartile consensus filtering and multi-round pseudo-label feedback adds no consistent gain, which we explain via mutual cancellation of error gradients under continuous squared loss and fixed-point contraction of self-labeling. Under LeWM's official SADL protocol for cross-entropy-method (CEM) closed-loop planning, inserting calibrated Mahalanobis distances as terminal costs with fixed planner hyperparameters raises TwoRoom success rates from $94.7\%$--$95.3\%$ to $99.3\%$--$99.7\%$ at $5\%$ budget (while pure variance standardization changes almost nothing); on contact-rich PushT, improved global positional distance ordering does not translate into planning gains, marking the task boundary of geometric calibration transfer to control.

\end{abstract}

\section{Introduction}
Joint-Embedding Predictive Architectures (JEPAs) predict target latent representations rather than reconstructing pixels, offering a compact route to representation learning and world modeling \cite{lecun2022jepa,assran2023ijepa,maes2026lewm}. This line of work builds directly on the idea of modeling dynamics in a latent space to support downstream decision making \cite{ha2018world}. Self-supervised learning has long faced the risk of representational collapse: contrastive methods push apart different instances through negative samples \cite{chen2020simclr}, whereas non-contrastive methods such as BYOL and Barlow Twins avoid collapse through asymmetric structures and decorrelation constraints \cite{grill2020byol,zbontar2021barlow}. Within the JEPA family, I-JEPA relies on target-encoder momentum averaging and predictor design \cite{assran2023ijepa}, while LeJEPA introduces explicit statistical regularization such as SIGReg to keep the embedding distribution close to an isotropic Gaussian \cite{balestriero2025lejepa,bardes2022vicreg}. In embodied world models such as LeWorldModel (LeWM), these statistical regularizers allow stable training on multi-environment pixel inputs without collapse \cite{maes2026lewm,sun2026sadl}.

Non-collapse in marginal feature statistics, however, does not imply that Euclidean distance in the latent space aligns with physical task geometry. Our earlier diagnostics on 12 publicly released pretrained LeWM and INTACT \cite{sun2026intact} encoders show that statistical anti-collapse regularization keeps the effective rank of test embeddings in a non-degenerate range of $7.07$--$13.39$, yet encoders trained with the same recipe under different random seeds differ sharply in how much they preserve a given physical variable. In the LeWM four-task group, for example, the linear probe $R^2$ for the actuator $x$ coordinate varies across $-0.339$, $0.821$, and $0.944$; more importantly, for the encoder whose probe $R^2$ reaches $0.944$, the Spearman correlation between pairwise latent Euclidean distances and pairwise physical differences along that variable is only $0.221$. On TwoRoom, all tested encoders fail to linearly read out the target position, with probe $R^2$ close to zero or negative. Consequently, when downstream control, retrieval, or state comparison relies directly on Euclidean distance between latent points, an uncalibrated JEPA latent geometry may allocate substantial metric capacity to non-task directions while compressing the directions that actually determine physical proximity.

When abundant physical state labels are available, direct supervision can address this mismatch; in many settings where a pretrained world model is already deployed, however, the backbone should not be freely modified and precise physical labels are scarce. We therefore study the following post-hoc geometric calibration problem: given a pretrained JEPA encoder with completely frozen parameters, and given ground-truth physical state labels for only $1\%$--$5\%$ of training frames, how can we calibrate the latent relational geometry so that pairwise Euclidean distances on held-out test frames better reflect physical proximity?

Several existing routes face obstacles. First, directly fine-tuning the encoder backbone with small-batch pairwise distance losses can rapidly damage existing representations: in our pilot runs, full-parameter fine-tuning at learning rate $10^{-4}$ for just 30 steps reduced the PushT test pairwise distance correlation from $0.5882$ to $0.5145$--$0.5558$ and the mean task probe $R^2$ to $0.001$--$0.215$. Second, densely aligning latent geometry with privileged physical states during training (as in SCALE \cite{hu2026scale}) is effective but requires dense privileged state labels during pretraining or a dedicated training phase, and therefore does not apply directly to already trained general-purpose weights. Third, fitting a linear map purely from a few labeled pairs faces a dimensional bottleneck: at a $1\%$ label budget only about $36$ labeled frames are available on average, so feature difference vectors between labeled pairs span at most a $35$-dimensional subspace of a frozen feature space of dimension $d=192$. Strengthening regularization alone improves linear decodability but cannot supply metric constraints outside that anchor subspace. Fourth, distilling from off-the-shelf external pretrained encoders inherits their metric templates: if an external encoder was never trained on the target physical distances, its pairwise distance profile is systematically misaligned with the target geometry, and blindly distilling its mean distances pulls the student toward the wrong metric structure. Our earlier experiments and DiPat-inspired \cite{liu2026dipat} attempts showed that even consensus filtering between two external sources, which discards pairs on which the sources disagree, yields distilled metrics that mostly underperform direct supervision on PushT and TwoRoom and fall far short of internal source construction.

Our core idea is \emph{internal relation source construction}: rather than borrowing distance templates from external encoders, we use the few available physical distance labels to train a nonlinear relational scoring model in the student's own feature space, let it estimate distances for a large pool of unlabeled training frame pairs, and use these dense pseudo-distances to calibrate the latent metric. The intuition is twofold. About $36$ anchor frames provide direct constraints in at most a $35$-dimensional subspace, whereas a nonlinear relation teacher trained on their ground-truth distances can propagate supervision along the physical manifold to tens of thousands of unlabeled pairs. Distilling this dense relation field through a globally shared linear metric map can then filter out pairwise non-metric extrapolation residuals of the teacher and recover a metric ordering closer to physical distance. We examine not only whether this procedure works, but why it works and which additional filtering and feedback stages are unnecessary.

Our main contributions are as follows:
\begin{enumerate}
    \item \textbf{Internal relation source calibration for frozen JEPAs.} We propose a complete post-hoc geometric calibration pipeline that updates no parameters of the pretrained encoder. It trains an internal nonlinear relation teacher solely on physical distance labels of $1\%$--$5\%$ labeled frame pairs, generates dense pseudo-distance targets on a pool of frame pairs whose endpoints are both unlabeled, and distills this field jointly with labeled ground-truth anchoring into a zero-initialized linear residual map. The method uses no external model weights as teachers, reads no physical ground truth of test or unlabeled frames, and selects no hyperparameters on validation labels. Under 10-seed paired tests across multiple label budgets on PushT and TwoRoom, internal relation source construction with one fixed hyperparameter setting consistently outperforms pure ground-truth supervision, external-source mean distillation, and external-source consensus filtering. Compared in the same batch with a three-level pure-supervision regularization grid ($\lambda_{\mathrm{reg}}\in\{0.05,0.5,5.0\}$) on the main backbone, it achieves a strictly higher mean than the best grid value in four of the five dataset--budget combinations (paired-significant on PushT $2\%$ and $5\%$) and is statistically indistinguishable from the best grid value on TwoRoom $1\%$. Reproduction across three independent pretrained backbone seeds ($3072$, $3073$, $3074$) further shows positive mean differences over both external-source baselines in all $15$ backbone--task--budget combinations.
    \item \textbf{A mechanistic account with formal derivation and empirical closure.} We write student latent distance as a Mahalanobis distance with metric $M=(I+W)(I+W)^\top$ and prove that squared-distance supervision on sparse labeled anchors is exactly insensitive to metric degrees of freedom supported on the orthogonal complement of the anchor subspace (at least $(d-L+1)(d-L+2)/2$ unobservable symmetric metric degrees of freedom). Combining local interpolation on a low-dimensional physical manifold, orthogonal projection of teacher pseudo-distances onto a global linear metric family with non-metric residual filtering, and a bias--variance trade-off between teacher pseudo-label noise variance and student function-class capacity, we explain two seemingly paradoxical phenomena: the distilled linear student's test distance correlation is far higher than direct test predictions of its nonlinear teacher ($0.81$--$0.85$ versus about $0.40$ on PushT), and a low-capacity linear student outperforms a higher-capacity MLP student on TwoRoom while matching it on PushT.
    \item \textbf{Boundaries between effective mechanisms and unnecessary refinements.} Systematic ablations separate the operative mechanism from inherited modifications and provide negative evidence, together with mechanistic explanations, for transferring DiPat-style operations to continuous geometry. Source-construction ablations show that the gains come from training a nonlinear relation teacher on physical distance labels and propagating its predictions to dense unlabeled pairs, rather than from self-distillation of backbone geometry, and do not strictly require splitting features into two half-spaces (a capacity-matched single-relation teacher is a simpler variant). By contrast, adding DiPat-style quartile consensus filtering and multi-round pseudo-label feedback on top of the internal source brings no consistent statistical gain. Offline subset diagnostics, distance-stratified matching, $50\%$ pseudo-label noise injection, and per-round student re-initialization controls show why: under continuous squared-error regression, zero-mean or non-systematic pseudo-label errors mainly change loss constants and gradient variance rather than the expected minimizer, and continuous self-labeling feedback contracts toward a function fixed point rather than bootstrapping through discrete label flips.
\end{enumerate}

It is important to situate the lineage of ideas and methods precisely. Training a metric teacher on labeled data, generating pseudo-labels, and training a student with both pseudo-labels and ground-truth supervision is an established self-training paradigm in metric learning (e.g., SLADE \cite{duan2021slade}), and shares its roots with general knowledge distillation \cite{hinton2015distilling}. Relational knowledge distillation (RKD \cite{park2019rkd}), self-supervised pseudo-label metric learning \cite{kim2022selftaught}, and Born-Again networks in which a student of identical capacity can surpass its teacher \cite{furlanello2018ban} are likewise well established. The internal multi-mode source and the principle of ``admit consensus, never overwrite ground-truth labels'' originate from DiPat \cite{liu2026dipat}. We do not claim novelty for the generic ``teacher training--pseudo-labeling--student distillation'' pipeline itself. Instead, we focus on a specific problem that has received little characterization: \emph{post-hoc calibration of frozen JEPA latent distance geometry under few-shot physical labels}, for which we provide systematic evidence on internal sources versus external-source templates and pure supervision, a derivable and testable explanation of its effectiveness, and explicit boundaries for why consistency filtering and iterative feedback fail in continuous relational geometry.

\section{Related Work}

\subsection{JEPA anti-collapse and geometric alignment}
Early non-contrastive self-supervised methods prevent representational degeneration primarily through momentum encoders, asymmetric predictors, or feature decorrelation, as in BYOL \cite{grill2020byol}, Barlow Twins \cite{zbontar2021barlow}, and VICReg \cite{bardes2022vicreg}, forming a line distinct from contrastive SimCLR \cite{chen2020simclr} which relies on negative pairs. LeCun \cite{lecun2022jepa} systematically articulated the JEPA proposal, emphasizing prediction of future or context representations in an abstract latent space to avoid pixel-level redundancy. I-JEPA \cite{assran2023ijepa} applies this idea to masked image patch prediction, and V-JEPA \cite{bardes2024vjepa} shows that pure feature prediction suffices to learn general video representations; its downstream evaluation likewise uses a frozen pretrained backbone with a lightweight readout, matching our setting of freezing the encoder and calibrating only a post-hoc metric. LeJEPA \cite{balestriero2025lejepa} proposes isotropic Gaussian embeddings as an optimal statistical criterion and constrains the embedding distribution with regularizers such as SIGReg. LeWorldModel \cite{maes2026lewm} extends this direction to end-to-end world model learning from pixels and demonstrates stable planning. Recent analyses of world model geometry point out that, beyond representational collapse, demand--supply geometric mismatch and planning geometry alignment matter (SADL \cite{sun2026sadl}), and INTACT \cite{sun2026intact} studies world model representations through intent--action isomorphism. The work most complementary to ours is SCALE \cite{hu2026scale}: SCALE aligns JEPA latent geometry densely with privileged physical state information \emph{during} model training to improve planning, whereas we address \emph{post-hoc} metric calibration after pretraining, with a frozen encoder and only $1\%$--$5\%$ physical labels. Our method therefore requires no retraining of the world model backbone and differs from SCALE in problem stage, supervision density, and information conditions.

\subsection{Semi-supervised self-training, metric distillation, and pseudo-label relation learning}
Mean Teacher \cite{tarvainen2017meanteacher} and FixMatch \cite{sohn2020fixmatch} propagate label information to unlabeled samples through teacher predictions or consistency constraints, but their objectives are largely built around class outputs. Discriminative metric learning supervised by pairwise distances dates back to Chopra et al. \cite{chopra2005metric}, and Weinberger and Saul \cite{weinberger2009lmnn} systematically studied learning a global linear transformation to adapt Mahalanobis distances for nearest-neighbor classification. Knowledge distillation was popularized by Hinton et al. \cite{hinton2015distilling}; Born-Again Networks \cite{furlanello2018ban} showed that students of identical architecture can surpass their teachers, echoing RKD's \cite{park2019rkd} observation that relational distillation can train compact students that sometimes exceed the teacher. RKD \cite{park2019rkd} introduced distance-wise and angle-wise relational distillation; we adopt the subset-normalized squared-error form of distance-wise relational loss.

SLADE \cite{duan2021slade} is the closest direct predecessor to our pipeline: it trains a distance metric teacher on labeled data, generates pseudo-labels for unlabeled samples, uses both ground-truth and pseudo-labels during student training, and applies a feature-basis selection mechanism to retain high-confidence pseudo-labels against noise, validating on image retrieval benchmarks. Self-Taught Metric Learning without Labels \cite{kim2022selftaught} bootstraps metric structure by alternating between predicting class-equivalence pseudo-labels and learning a metric, in both label-free and semi-supervised settings. Liu et al. \cite{liu2018metrictransfer} use a transferred metric to propagate labels to a large pool of unannotated images to expand supervision; more generally, graph label propagation in semi-supervised learning \cite{zhu2003harmonic} diffuses discrete class soft labels on a fixed similarity graph. Our mechanism differs clearly from graph label propagation: we do not diffuse class labels on a fixed similarity graph, but learn a parameterized pairwise distance function on physical ground-truth distances and use its dense scalar pseudo-distances as distillation targets to train a globally shared Mahalanobis metric matrix $M$, whose calibration capability comes from global geometric direction constraints of the metric matrix rather than label diffusion itself. Relative to these works, our contribution is not to reinvent self-training or relational distillation, but: (1) to use the teacher not as the final retrieval embedding network, but as an intermediate internal source producing \textbf{continuous scalar relational distances}, with the student constrained to a global linear metric correction; (2) to study and test the metric projection and capacity-based noise-filtering mechanism behind the ``weak teacher direct test correlation, strong distilled linear student'' phenomenon in frozen JEPA spaces, deriving testable conditions; and (3) to subject DiPat-style multi-mode and consensus-filtering mechanisms to controlled head-to-head comparisons and negative boundary analyses on the same benchmark.

\subsection{DiPat's differentiated source construction and consensus principle}
DiPat (Differentiated Information Mining) \cite{liu2026dipat} proposes independent patterns for semi-supervised graph node classification: label-slot mapping (e.g., mapping class $y$ to $2y$ and $2y+1$ with a marker vector) encourages different modes within a shared model to learn distinct predictors rather than degenerating into the same function. Pseudo-labels are admitted based on inter-mode consistency, while labeled samples always receive ground-truth supervision and are never overwritten by pseudo-labels. DiPat's central mechanism uses disagreement between differentiated modes to localize unreliable supervision, reduces directional interference from erroneous pseudo-labels through consensus admission, and progressively expands consensus over multiple feedback rounds. We carry over its principles of ``constructing supervision internally from differentiated modes, prioritizing ground truth on labeled positions, and never overwriting ground truth with pseudo-labels'' into continuous latent physical distance geometry: ground-truth physical distances of labeled pairs form an independent supervision term that is never mixed into or overwritten by pseudo-labels, and the internal source uses two orthogonal half-space input views with a mode marker to encourage two distinct relational fields. To test which of these mechanisms remain necessary in continuous relational geometry, we evaluate quartile consensus filtering and iterative feedback as controlled ablations.

\section{Problem Setup and Internal Relation Source Method}

\subsection{Motivating evidence: latent distance mismatch under statistical non-collapse}
\label{subsec:motivation}
To clarify what is being calibrated, we briefly summarize offline geometric diagnostics on 12 publicly released pretrained encoders (LeWM and INTACT in four-task and single-task configurations, across several seeds). Across all 12 models, the mean standard deviation across feature dimensions is $0.802$--$0.941$, and the test embedding effective rank of the LeWM four-task group is $7.07$--$9.13$ ($9.49$--$13.39$ in the other groups), confirming that representations do not collapse after statistical anti-collapse regularization. The status of physical variables in Euclidean metric structure is nevertheless unstable. In the LeWM four-task group, the actuator $x$ linear probe $R^2$ across three seeds is $-0.339$, $0.821$, and $0.944$, while the Spearman correlation between latent Euclidean pair distances and univariate physical distance differences of that coordinate is only $0.137$, $0.327$, and $0.221$. For block $x$, probe $R^2$ decreases from $0.958$ to $0.431$ across seeds, yet its univariate latent distance correlation stays at $0.717$--$0.775$. On TwoRoom, all models achieve very high linear probe $R^2$ for the agent position, yet consistently fail to preserve target position in a linearly readable metric. Image latent prediction combined with statistical anti-collapse regularization thus underdetermines \emph{which physical directions govern Euclidean distance}, whereas downstream state comparison and planning rely on pairwise latent Euclidean distances themselves.

\subsection{Data splits, label budgets, and the information firewall}
\label{subsec:data}
We evaluate on two physical environment subsets of the LeWorldModel benchmark: PushT and TwoRoom. Each environment file contains $6{,}000$ image frames, split by a predefined split field into $3{,}600$ training frames and $2{,}400$ test frames. The encoder uses frozen weights of the publicly released LeWM four-task model with seed $3073$; we extract temporal-mean features after the last layer of the projector (dimension $d=192$), standardize each dimension by subtracting the mean and dividing by the standard deviation computed on training frames (adding $10^{-6}$ to the standard deviation), and denote the resulting standardized backbone features by $\boldsymbol{h}_i \in \mathbb{R}^{192}$. The student encoder backbone remains frozen throughout.

For each dataset, given a label budget ratio $r_{\mathrm{lab}}\in\{0.01,0.02,0.05\}$ (corresponding to $1\%$, $2\%$, and $5\%$ on PushT, and to evaluating $1\%$ and $5\%$ on TwoRoom), an independent Bernoulli mask (random seed $10000+s$) samples a labeled subset $\mathcal{I}_{\mathrm{lab}}$ of the $3{,}600$ training frames with expected size $L = r_{\mathrm{lab}} N_{\mathrm{tr}}$ of approximately $36$, $72$, or $180$ frames. The remaining training frames form the unlabeled training pool $\mathcal{I}_{\mathrm{unlab}}$ (roughly $3{,}564$ to $3{,}420$ frames). The physical state vector $\boldsymbol{y}_i$ consists of the first three core position coordinates on PushT (actuator $x$, actuator $y$, block $x$) and four position coordinates on TwoRoom (agent $x, y$ and target $x, y$). We standardize each coordinate by its mean and standard deviation over all training frames to obtain $\tilde{\boldsymbol{y}}_i$, and define the ground-truth pairwise physical distance as
\begin{equation}
D_{ij} = \big\|\tilde{\boldsymbol{y}}_i - \tilde{\boldsymbol{y}}_j\big\|_2 .
\label{eq:gt_dist}
\end{equation}
Standardizing coordinates before taking the norm prevents axes with larger numerical scales from dominating Euclidean distance by themselves.

Training and evaluation obey a strict information firewall. Physical state vectors and pairwise ground-truth distances $D_{ij}$ belonging to unlabeled frames ($\mathcal{I}_{\mathrm{unlab}}$) never enter the teacher or student losses, early stopping, or hyperparameter selection. All models are trained for a fixed number of epochs ($150$ for the teacher, $200$ for the student), and final-epoch parameters are used directly. Test features and physical ground truth of the $2{,}400$ test frames are computed only inside offline evaluation functions and never used for backpropagation or threshold tuning. Test pair indices consist of $20{,}000$ index pairs generated once with fixed seed $777$ and shared across all conditions and seeds. Precomputing $D_{ij}$ on the full matrix serves only to index labeled-pair ground truth on $\mathcal{I}_{\mathrm{lab}}$ and to compute offline test metrics; pseudo-label targets on unlabeled pool pairs never use $D_{ij}$ (the single exception is the row explicitly marked as an offline diagnostic oracle in Section~\ref{sec:src_ablation}, which serves only as an upper reference and is excluded from deployable method rankings).

\subsection{Stage 1: training an internal relation source on physical distance labels}
We construct two internal relational modes with differentiated input views in the student's own base feature coordinate system $\{\boldsymbol{h}_i\}$. Specifically, a fixed random orthogonal matrix $\boldsymbol{Q}\in\mathbb{R}^{d\times d}$ obtained from QR decomposition of a standard normal matrix (generation seed $88000+s$, independent of student weight initialization) rotates the standardized features, which are then standardized column-wise:
\begin{equation}
\boldsymbol{s}_i = \mathrm{zs}_{\mathrm{col}}\big(\boldsymbol{h}_i^{\top}\boldsymbol{Q}\big)^{\top}, \qquad \boldsymbol{s}_i \in \mathbb{R}^{192}.
\end{equation}
Orthogonal rotation preserves original Euclidean pairwise distances ($\|\boldsymbol{h}_i-\boldsymbol{h}_j\|_2 = \|\boldsymbol{h}_i\boldsymbol{Q}-\boldsymbol{h}_j\boldsymbol{Q}\|_2$) while reorganizing the coordinate basis seen by the nonlinear regression network. We split the $192$-dimensional vector $\boldsymbol{s}$ into two complementary $96$-dimensional orthogonal half-spaces $\boldsymbol{s}^{(0)} = s_{0:96}$ and $\boldsymbol{s}^{(1)} = s_{96:192}$. Mode $v\in\{0,1\}$ reads only its own half-space block and concatenates a one-hot mode indicator $\boldsymbol{e}_v\in\mathbb{R}^2$ (echoing DiPat's mode-marker pathway):
\begin{equation}
\boldsymbol{u}_{ij}^{(v)} = \Big[\, \boldsymbol{s}_i^{(v)}+\boldsymbol{s}_j^{(v)} \;;\; \big|\boldsymbol{s}_i^{(v)}-\boldsymbol{s}_j^{(v)}\big| \;;\; \boldsymbol{e}_v \,\Big] \in \mathbb{R}^{194}.
\label{eq:pair_input}
\end{equation}
The $[s_i+s_j,\,|s_i-s_j|]$ input representation makes pairwise predictions symmetric under swapping the two endpoints: $s_i+s_j$ encodes midpoint context and $|s_i-s_j|$ encodes difference magnitude, so the network can sense both positional offsets and local region context. The two modes share a hidden trunk but have separate input stem layers and output heads. The exact forward computation is
\begin{equation}
g_{\theta_v}(i,j) = \boldsymbol{w}_{v,\mathrm{hd}}^{\top}\,\mathrm{GELU}\!\Big(\boldsymbol{W}_{\mathrm{trk}}\,\mathrm{GELU}\!\big(\boldsymbol{W}_{v,\mathrm{st}}\boldsymbol{u}_{ij}^{(v)}+\boldsymbol{b}_{v,\mathrm{st}}\big)+\boldsymbol{b}_{\mathrm{trk}}\Big) + b_{v,\mathrm{hd}},
\label{eq:teacher_fwd}
\end{equation}
where $\boldsymbol{W}_{v,\mathrm{st}}\in\mathbb{R}^{256\times194}$ and $\boldsymbol{b}_{v,\mathrm{st}}$ form the mode-specific input layer, $\boldsymbol{W}_{\mathrm{trk}}\in\mathbb{R}^{256\times256}$ and $\boldsymbol{b}_{\mathrm{trk}}$ form the shared trunk, and $\boldsymbol{w}_{v,\mathrm{hd}}\in\mathbb{R}^{256}$ and $b_{v,\mathrm{hd}}$ form the mode-specific output head. The network has roughly $232{,}000$ parameters (exact layer dimensions in Appendix~\ref{app:repro}).

Teacher training is pure pretraining with no pseudo-label feedback: $150$ epochs in total, where epoch $t$ activates only mode $v = t \bmod 2$ (the two modes alternate every epoch). A labeled candidate pair pool is pre-sampled by drawing $4{,}096$ index pairs from $\mathcal{I}_{\mathrm{lab}}$ and removing self-pairs (generator seed $300000+s$); each epoch draws a minibatch of $P=2{,}048$ labeled pairs from this pool and minimizes only the subset-standardized squared error against ground-truth physical distances:
\begin{equation}
\mathcal{L}_{\mathrm{src}}^{(t)}(\theta_{v}) = \frac{1}{P}\sum_{k=1}^{P}\Big(\mathrm{zs}\big(g_{\theta_{v}}(a_k,b_k)\big) - \mathrm{zs}\big(D_{a_k b_k}\big)\Big)^2,
\label{eq:src_loss}
\end{equation}
where $\mathrm{zs}(\cdot)$ denotes mean-centering and division by standard deviation within the current batch. We use AdamW with learning rate $3\times10^{-3}$ and weight decay $0$. Because each mode fits physical distances using only its own half-space, their predictor functions do not coincide exactly, and averaging them for pool pseudo-labels provides modest ensemble noise reduction (Section~\ref{sec:src_ablation} directly tests the size of this effect against a parameter-matched single-relation teacher).

\subsection{Stage 2: generating dense pool pseudo-distances and distilling linear student geometry}
After pretraining, the teacher parameters are frozen. We draw $32{,}768$ index pairs with replacement from the \textbf{unlabeled training frame} set $\mathcal{I}_{\mathrm{unlab}}$ using a fixed random generator (seed $50000+s$) and remove self-pairs $i=j$, obtaining the candidate pool $\mathcal{P}_{\mathrm{pool}}$ (effective size about $3.276\times10^{4}$ pairs; both endpoints of every pair are frames that never received physical label supervision). The frozen teachers compute pseudo-distances on these pool pairs, averaged across the two modes as a single fixed target:
\begin{equation}
\hat{u}_{ij} = \frac{1}{2}\big(g_{\theta_0}(i,j) + g_{\theta_1}(i,j)\big), \qquad (i,j)\in\mathcal{P}_{\mathrm{pool}} .
\label{eq:pool_target}
\end{equation}
We apply neither consensus filtering nor iterative feedback here: the target $\hat{u}_{ij}$ stays fixed throughout student training, avoiding non-stationary pseudo-label switching noise. By default we use the full pool without filtering (our default implementation); static consensus-subset filtering and iterative feedback are evaluated as ablations in Section~\ref{sec:dipat_boundary}.

\begin{figure}[t]
\centering
\includegraphics[width=\textwidth]{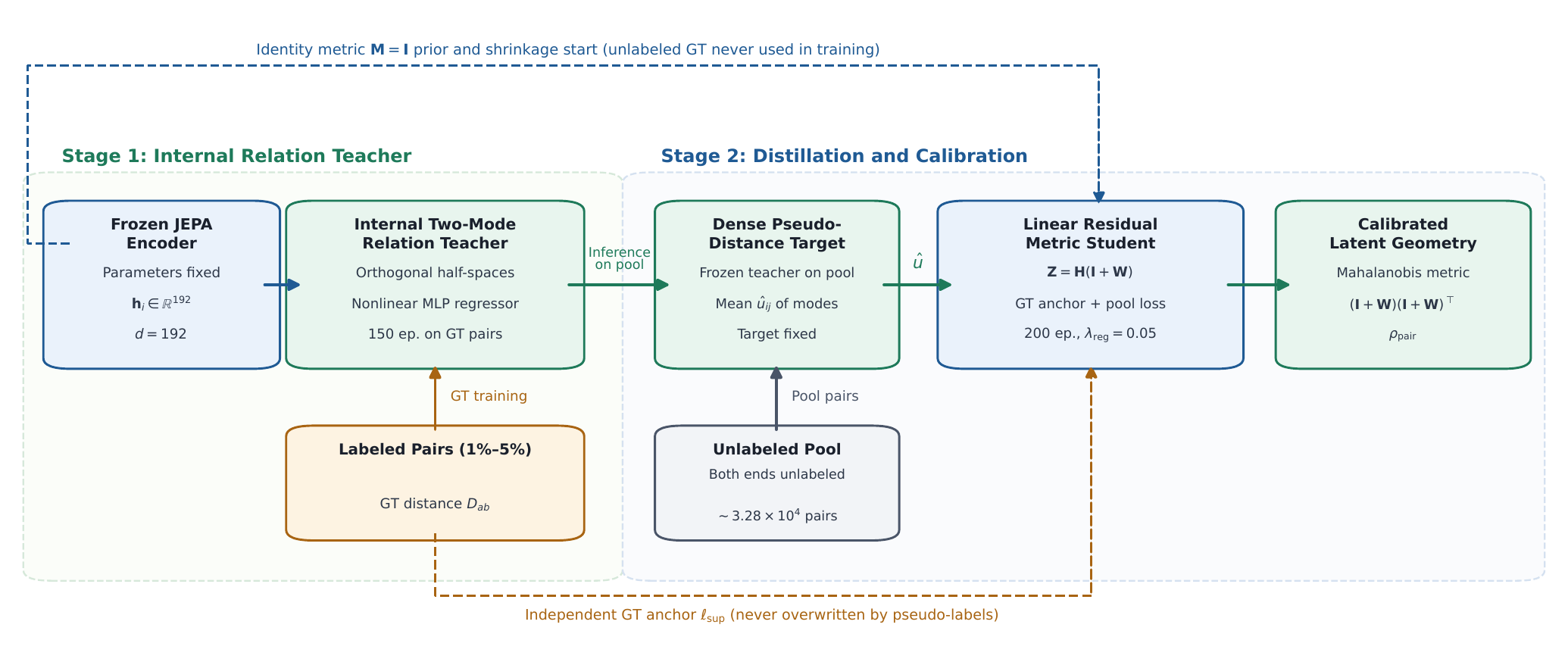}
\caption{Overview of internal relation source calibration. Stage 1 trains a two-half-space internal relation teacher solely on ground-truth physical distances of labeled pairs. Stage 2 generates dense pseudo-distances on a pool of training frame pairs whose endpoints are both unlabeled, using the frozen teachers, and calibrates a zero-initialized linear residual map jointly with labeled ground-truth anchoring and Frobenius regularization. The pretrained JEPA backbone stays frozen throughout; test data and unlabeled-frame ground-truth labels never enter training or model selection.}
\label{fig:pipeline}
\end{figure}

The student mapping is a zero-initialized linear residual on top of standardized base features:
\begin{equation}
\boldsymbol{z}_i = \boldsymbol{h}_i + \boldsymbol{h}_i\boldsymbol{W}, \qquad \boldsymbol{W}\in\mathbb{R}^{192\times192},\quad \boldsymbol{W}^{(0)} = \boldsymbol{0}.
\label{eq:student_map}
\end{equation}
Following RKD's distance-wise relation loss \cite{park2019rkd}, for a pair subset $\mathcal{S}$, student distance $r_{ij}(\boldsymbol{W}) = \|\boldsymbol{z}_i-\boldsymbol{z}_j\|_2$, and target values $\tau_{ij}$, we define subset-standardized squared error:
\begin{equation}
\ell_{\mathrm{rel}}(\mathcal{S},\tau) = \frac{1}{|\mathcal{S}|}\sum_{(i,j)\in\mathcal{S}}\Big(\mathrm{zs}_{\mathcal{S}}\big(r(\boldsymbol{W})\big)_{ij} - \mathrm{zs}_{\mathcal{S}}(\tau)_{ij}\Big)^2 .
\label{eq:rel_loss}
\end{equation}
Each training epoch combines two supervision terms:
\begin{itemize}
    \item \textbf{Labeled ground-truth anchor term} $\ell_{\mathrm{sup}}$: draw $P_{\mathrm{lab}}=2{,}048$ labeled pairs uniformly from $\mathcal{I}_{\mathrm{lab}}$ and compute $\ell_{\mathrm{rel}}(\mathcal{S}_{\mathrm{lab}}, D)$. This term prevents pseudo-label distillation from pulling the student away from true physical scale and direction, and mirrors DiPat's principle of never overwriting ground-truth labels. In pure pseudo-label distillation ablations its weight is set to $0$.
    \item \textbf{Dense pool distillation term} $\ell_{\mathrm{pool}} = \ell_{\mathrm{rel}}(\mathcal{P}_{\mathrm{pool}}, \hat{u})$: matches the student's global distance structure to the dense relation field provided by the internal teachers on unlabeled training pairs.
\end{itemize}
The total loss is
\begin{equation}
\mathcal{L}(\boldsymbol{W}) = w_{\mathrm{sup}}\,\ell_{\mathrm{sup}} + w_{\mathrm{pool}}\,\ell_{\mathrm{pool}} + \frac{\lambda_{\mathrm{reg}}}{d}\|\boldsymbol{W}\|_F^2 ,
\label{eq:student_total}
\end{equation}
with defaults $w_{\mathrm{sup}}=w_{\mathrm{pool}}=1$ and $\lambda_{\mathrm{reg}}=0.05$. We optimize $\boldsymbol{W}$ with AdamW (learning rate $0.02$, weight decay $0$) for $200$ epochs and evaluate the final iterate. Figure~\ref{fig:pipeline} and Algorithm~\ref{alg:insrc} summarize the full procedure. For brevity, we refer to the default ``internal two-mode relation source + full-pool distillation'' method as \emph{internal relation source construction} (or \emph{internal source construction}).

\begin{algorithm}[t]
\caption{Geometry calibration via internal relation source construction}
\label{alg:insrc}
\begin{algorithmic}[1]
\Require Frozen encoder features $\{\boldsymbol{h}_i\}_{i=1}^{N_{\mathrm{tr}}}$, labeled index set $\mathcal{I}_{\mathrm{lab}}$, unlabeled training index set $\mathcal{I}_{\mathrm{unlab}}$, labeled-pair ground-truth distances $\{D_{ab}:a,b\in\mathcal{I}_{\mathrm{lab}}\}$
\State Sample random orthogonal rotation $\boldsymbol{Q}$, compute $\boldsymbol{s} = \mathrm{zs}_{\mathrm{col}}(\boldsymbol{h}^{\top}\boldsymbol{Q})^{\top}$; initialize two-mode network $g_{\theta_0}, g_{\theta_1}$ (Eq.~\eqref{eq:teacher_fwd})
\For{epoch $t=0,\dots,149$}
    \State Set $v\leftarrow t\bmod 2$; sample $2{,}048$ labeled pairs and update $\theta_v$ with $\mathcal{L}_{\mathrm{src}}^{(t)}(\theta_v)$ from Eq.~\eqref{eq:src_loss}
\EndFor
\State Sample pool $\mathcal{P}_{\mathrm{pool}}$ from $\mathcal{I}_{\mathrm{unlab}}$ (excluding self-pairs); precompute and freeze $\{\hat{u}_{ij}\}_{(i,j)\in\mathcal{P}_{\mathrm{pool}}}$ with the frozen teachers using Eq.~\eqref{eq:pool_target}
\State Initialize student $\boldsymbol{W}\leftarrow \boldsymbol{0}$, AdamW optimizer with learning rate $0.02$
\For{epoch $=1,\dots,200$}
    \State Sample $2{,}048$ labeled pairs from $\mathcal{I}_{\mathrm{lab}}$; compute $\ell_{\mathrm{sup}}=\ell_{\mathrm{rel}}(\mathcal{S}_{\mathrm{lab}},D)$ and $\ell_{\mathrm{pool}}=\ell_{\mathrm{rel}}(\mathcal{P}_{\mathrm{pool}},\hat{u})$
    \State Update $\boldsymbol{W}$ with the total loss in Eq.~\eqref{eq:student_total}
\EndFor
\State \Return Calibrated representations $\boldsymbol{z}_i = \boldsymbol{h}_i + \boldsymbol{h}_i\boldsymbol{W}$
\end{algorithmic}
\end{algorithm}

\section{Why Internal Source Construction Works: Mechanism and Mathematical Derivation}
\label{sec:theory}
This section gives a unified explanatory framework linking why internal source construction can outperform pure supervision, why the student can outperform direct test predictions of its own teacher, and when student capacity choice changes, deriving three testable predictions that are examined experimentally in Section~\ref{sec:results}.

\subsection{Student distance as a near-identity Mahalanobis metric}
In row-vector notation the student map is $\boldsymbol{z}_i^{\mathrm{row}} = \boldsymbol{h}_i^{\mathrm{row}}(\boldsymbol{I}+\boldsymbol{W})$. To match standard quadratic-form notation, we treat feature vectors as $d$-dimensional column vectors (so $\boldsymbol{h}_i$ below corresponds to $\boldsymbol{h}_i^{\mathrm{row}\top}$): right multiplication by $\boldsymbol{I}+\boldsymbol{W}$ on row vectors is equivalent to left multiplication by $(\boldsymbol{I}+\boldsymbol{W})^{\top}$ on column vectors. Let the column displacement vector be $\boldsymbol{\delta}_{ij} = \boldsymbol{h}_i - \boldsymbol{h}_j \in \mathbb{R}^{d}$. The squared student Euclidean distance is
\begin{equation}
r_{ij}(\boldsymbol{W})^2 = \boldsymbol{\delta}_{ij}^{\top}(\boldsymbol{I}+\boldsymbol{W})(\boldsymbol{I}+\boldsymbol{W})^{\top}\boldsymbol{\delta}_{ij} = \boldsymbol{\delta}_{ij}^{\top}\boldsymbol{M}\boldsymbol{\delta}_{ij},
\qquad \boldsymbol{M} \equiv (\boldsymbol{I}+\boldsymbol{W})(\boldsymbol{I}+\boldsymbol{W})^{\top} \succeq \boldsymbol{0}.
\label{eq:mahalanobis}
\end{equation}
Thus a linear residual student adjusts a Mahalanobis metric \cite{weinberger2009lmnn} on the latent space with metric matrix $\boldsymbol{M}$, which starts at $\boldsymbol{M}=\boldsymbol{I}$ and reproduces uncalibrated backbone Euclidean distance. Since $r=\sqrt{q}$ is smooth and monotone for $q>0$, minimizing the distance (rather than squared-distance) loss in Eq.~\eqref{eq:rel_loss} likewise constrains the relative structure of the quadratic form $\boldsymbol{\delta}_{ij}^{\top}\boldsymbol{M}\boldsymbol{\delta}_{ij}$. Near $\boldsymbol{W}=\boldsymbol{0}$, a first-order expansion gives $\boldsymbol{M} \approx \boldsymbol{I} + \boldsymbol{W} + \boldsymbol{W}^{\top}$, and $\|\boldsymbol{W}+\boldsymbol{W}^{\top}\|_F^2 \le 4\|\boldsymbol{W}\|_F^2$. The regularizer $\frac{\lambda_{\mathrm{reg}}}{d}\|\boldsymbol{W}\|_F^2$ therefore acts locally as a prior shrinking the metric tensor $\boldsymbol{M}$ toward the identity metric. This both curbs degenerate concentration of all distances into a few supervised directions and explains why stronger regularization makes pure supervision stay closer to the initial metric template: increasing $\lambda_{\mathrm{reg}}$ reduces low-rank shrinkage of pure supervision, but only by restricting deviation from the initial geometry.

\subsection{The subspace bottleneck of sparse anchor supervision}
\label{subsec:bottleneck}
Let $L$ be the number of labeled frames at the current label budget. Every displacement between labeled frames $\boldsymbol{\delta}_{ab}= \boldsymbol{h}_a - \boldsymbol{h}_b$ ($a,b\in\mathcal{I}_{\mathrm{lab}}$) is a linear combination of the centered anchor vectors $\{\boldsymbol{h}_a - \bar{\boldsymbol{h}}_{\mathrm{lab}}\}_{a\in\mathcal{I}_{\mathrm{lab}}}$. They therefore span a displacement subspace
\begin{equation}
\mathcal{V}_{\mathrm{lab}} = \mathrm{span}\big\{\boldsymbol{h}_a - \boldsymbol{h}_b : a,b\in\mathcal{I}_{\mathrm{lab}}\big\}, \qquad r_{\mathrm{lab}} \equiv \dim \mathcal{V}_{\mathrm{lab}} \le L-1 .
\end{equation}
The following proposition makes precise how many metric degrees of freedom labeled-pair distance losses can observe.

\begin{proposition}[Orthogonal-complement invariance of labeled anchor supervision]
\label{prop:subspace}
Let the student metric matrix $\boldsymbol{M}$ be the positive semidefinite matrix in Eq.~\eqref{eq:mahalanobis}. The differential of the map $\boldsymbol{W}\mapsto \boldsymbol{M}(\boldsymbol{W})$ at $\boldsymbol{W}=\boldsymbol{0}$, namely $\mathrm{d}\boldsymbol{M} = \mathrm{d}\boldsymbol{W} + \mathrm{d}\boldsymbol{W}^{\top}$, is surjective onto the space $\mathrm{Sym}^d$ of all real symmetric $d\times d$ matrices. Let $r_{\mathrm{lab}} = \dim\mathcal{V}_{\mathrm{lab}}$, and let $\boldsymbol{U}_\perp\in\mathbb{R}^{d\times(d-r_{\mathrm{lab}})}$ have orthonormal columns forming a basis of $\mathcal{V}_{\mathrm{lab}}^{\perp}$. For any symmetric matrix $\boldsymbol{S}\in\mathbb{R}^{(d-r_{\mathrm{lab}})\times(d-r_{\mathrm{lab}})}$ and any sufficiently small scalar $\epsilon$, there is a first-order perturbation direction of $\boldsymbol{W}$ inducing metric perturbation $\Delta\boldsymbol{M}=\epsilon\,\boldsymbol{U}_\perp\boldsymbol{S}\boldsymbol{U}_\perp^{\top}$ such that, up to first order, all labeled-pair squared distances are unchanged:
\begin{equation}
\boldsymbol{\delta}_{ab}^{\top}\big(\boldsymbol{M}+\Delta\boldsymbol{M}\big)\boldsymbol{\delta}_{ab} = \boldsymbol{\delta}_{ab}^{\top}\boldsymbol{M}\boldsymbol{\delta}_{ab}.
\end{equation}
Consequently, the first-order gradient of any loss depending only on labeled-pair distances vanishes along this family of metric perturbation directions. The dimension of these unobservable symmetric metric degrees of freedom is at least
\begin{equation}
N_{\mathrm{unobs}} = \frac{(d-r_{\mathrm{lab}})(d-r_{\mathrm{lab}}+1)}{2} \;\ge\; \frac{(d-L+1)(d-L+2)}{2}.
\end{equation}
\end{proposition}

\begin{proof}
It suffices to verify that the inner product vanishes: since $\boldsymbol{\delta}_{ab}\in\mathcal{V}_{\mathrm{lab}}$, we have $\boldsymbol{U}_\perp^{\top}\boldsymbol{\delta}_{ab}=\boldsymbol{0}$, and hence
\[
\boldsymbol{\delta}_{ab}^{\top}\big(\boldsymbol{U}_\perp\boldsymbol{S}\boldsymbol{U}_\perp^{\top}\big)\boldsymbol{\delta}_{ab}
= (\boldsymbol{U}_\perp^{\top}\boldsymbol{\delta}_{ab})^{\top}\boldsymbol{S}\,(\boldsymbol{U}_\perp^{\top}\boldsymbol{\delta}_{ab}) = 0 .
\]
This holds for all $a,b\in\mathcal{I}_{\mathrm{lab}}$, so the first-order variation of any loss depending solely on $\{r_{ab}(\boldsymbol{W})\}_{a,b\in\mathcal{I}_{\mathrm{lab}}}$ along these directions is zero. Any symmetric matrix $\Delta\boldsymbol{M}$ is directly realized by $\mathrm{d}\boldsymbol{W}=\frac{1}{2}\Delta\boldsymbol{M}$ (for which $\mathrm{d}\boldsymbol{W}+\mathrm{d}\boldsymbol{W}^{\top}=\Delta\boldsymbol{M}$), so the differential $\mathrm{d}\boldsymbol{M}$ is surjective onto $\mathrm{Sym}^d$. The free symmetric-matrix parameter count on the orthogonal complement subspace gives the lower bound $\binom{d-r_{\mathrm{lab}}+1}{2} = (d-r_{\mathrm{lab}})(d-r_{\mathrm{lab}}+1)/2$.
\end{proof}

Substituting our dimensions shows the severity of the bottleneck. With $d=192$ and $L\approx36$ at a $1\%$ label budget, $r_{\mathrm{lab}}\le 35$ and $d-r_{\mathrm{lab}}\ge 157$. At least $157\times158/2 = 12{,}403$ symmetric metric degrees of freedom are completely invisible to pure labeled-distance supervision, accounting for roughly $67\%$ of all $192\times193/2 = 18{,}528$ symmetric degrees of freedom. Looking only at axis directions, at least $192-35=157$ orthogonal displacement directions (about $82\%$) receive no direct supervised gradient signal. Even if all labeled frames happen to be in general position ($r_{\mathrm{lab}}=35$), feature displacements of test pairs fall largely in $\mathcal{V}_{\mathrm{lab}}^{\perp}$, where pure supervision is determined passively by the initial metric $\boldsymbol{M}=\boldsymbol{I}$ and the Frobenius shrinkage prior. This geometry explains why pure supervision at $1\%$ labels tends to overfit anchor-local directions and depress effective rank (dropping from $7.98$ to $3.44$ in Table~\ref{tab:geom_aux}), and why increasing regularization reduces this collapse without supplying geometric information beyond the anchors.

\subsection{How internal source construction breaks the subspace bottleneck: manifold interpolation and dense coverage}
\label{subsec:manifold}
Internal relation teachers and a directly fitted student $\boldsymbol{W}$ differ fundamentally in what function they learn. Direct student fitting only requires pairwise distances among the $L$ anchor frames to be accurate, whereas each teacher $g_{\theta_v}$ is a \emph{nonlinear relation regression function} defined on pair features $(\boldsymbol{s}_i,\boldsymbol{s}_j)$. It learns not only anchor values but also nonlinear mappings relating difference features $|s_i^{(v)}-s_j^{(v)}|$ and coordinate sums $s_i^{(v)}+s_j^{(v)}$ to distances. For this mapping to extrapolate physically meaningful distances on unlabeled training frames, we state the smoothness assumption explicitly and identify testable evidence for it.

\begin{assumption}[Local distance smoothness on the latent manifold]
\label{ass:manifold}
Training-frame features $\{\boldsymbol{h}_i\}$ extracted by a frozen JEPA for a given environment concentrate near a low-dimensional latent manifold governed by a few physical degrees of freedom \cite{tenenbaum2000isomap} (such as actuator and block poses on PushT, or two-dimensional agent and target positions on TwoRoom), and within manifold neighborhoods the standardized physical distance $D_{ij}$ is locally smooth as a function of pair features: $m(\boldsymbol{s}_i,\boldsymbol{s}_j)\approx \mathbb{E}[D_{ij}\mid \boldsymbol{h}_i,\boldsymbol{h}_j]$.
\end{assumption}

Under Assumption~\ref{ass:manifold}, a low-dimensional linear span $\mathcal{V}_{\mathrm{lab}}$ does not mean that the $L$ anchors are extremely sparse on the physical manifold: the intrinsic dimension $m$ of the physical manifold is much smaller than $d$ (for example, TwoRoom has only $4$ relevant physical coordinates in a $192$-dimensional feature space), so $36$ randomly sampled points can provide coarse local coverage of the low-dimensional physical coordinate manifold. By combining nonlinear features of difference and sum inputs, $g_{\theta_v}$ performs \emph{local interpolation on the physical manifold} between nearby unlabeled feature pairs, rather than high-dimensional linear extrapolation along a $35$-dimensional linear subspace.

\begin{figure}[t]
\centering
\includegraphics[width=\textwidth]{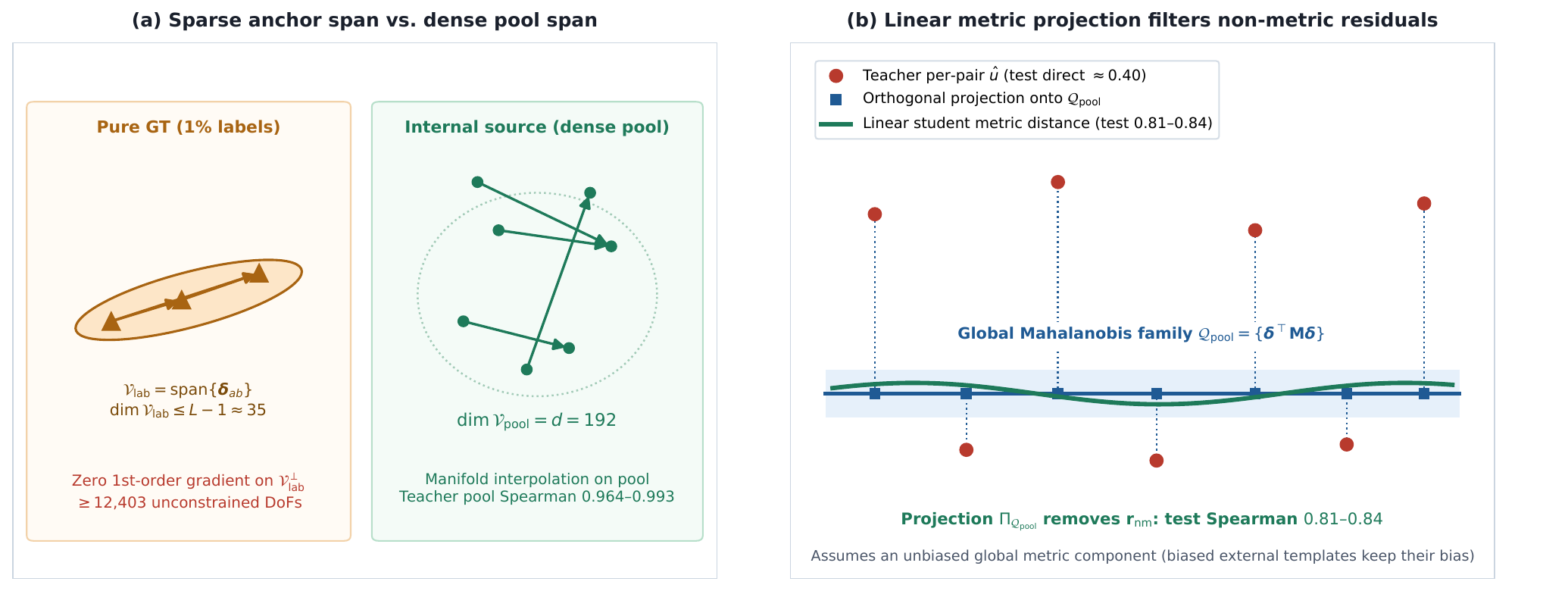}
\caption{Schematic of the mechanism behind internal relation source construction (conceptual illustration, not empirical data scatter). (a) Left: at a $1\%$ label budget about $36$ anchor frames span at most a $35$-dimensional displacement subspace, leaving many orthogonal-complement directions without direct supervised gradients. Right: the internal relation teacher interpolates locally on the low-dimensional physical manifold and propagates supervision to a dense displacement field covering the full space. (b) The teacher predicts each pair independently, producing non-metric residuals that depart from a global quadratic form and degrade direct test extrapolation; the linear student shares a single metric matrix $\boldsymbol{M}$, effectively projecting onto the subspace of Mahalanobis metrics and filtering out orthogonal residuals to recover test distance ordering.}
\label{fig:mech_concept}
\end{figure}

More directly, internal source construction changes the geometric domain of the student loss in two ways:
\begin{enumerate}
    \item \textbf{Displacement-direction coverage expands from $r_{\mathrm{lab}}\le L-1$ to $d$.} Endpoints of candidate pairs in $\mathcal{P}_{\mathrm{pool}}$ cover all unlabeled training frames (thousands of points). For $d$-dimensional data in general position, as soon as the number of unlabeled frames exceeds $d$, the pool displacements $\{\boldsymbol{h}_i-\boldsymbol{h}_j:(i,j)\in\mathcal{P}_{\mathrm{pool}}\}$ span all of $\mathbb{R}^d$ with probability $1$ ($\dim\mathcal{V}_{\mathrm{pool}} = 192$). The blind spot $\mathcal{V}_{\mathrm{lab}}^{\perp}$ identified in Proposition~\ref{prop:subspace} is therefore systematically covered by pool distillation: pool displacement vectors contain components along both the original anchor subspace and its orthogonal complement, giving student $\boldsymbol{M}$ pseudo-label gradient signals along all $192$ displacement directions.
    \item \textbf{Constraint scale and diversity expand from labeled pair counts to a dense relation field.} At a $1\%$ label budget there are at most $\binom{36}{2}=630$ distinct labeled pairs, whereas the internal teacher propagates them to about $3.276\times10^{4}$ pseudo-distances on distinct unlabeled pairs (covering part of the roughly $3.5\times10^{6}$ possible unlabeled pairs). Whether Assumption~\ref{ass:manifold} holds can be tested directly by pool fidelity: Section~\ref{sec:teacher_diag} measures Spearman correlation between teacher pool pseudo-distances and physical ground truth on pairs with both endpoints unlabeled, obtaining $0.9644$--$0.9933$ on PushT versus only $0.407$--$0.409$ for raw backbone Euclidean distances. This confirms that the teacher genuinely reconstructs a high-fidelity physical distance field without ever seeing ground-truth labels of those pool frames. Figure~\ref{fig:mech_concept}(a) contrasts sparse anchor-subspace constraints with full-space unlabeled displacement coverage.
\end{enumerate}

\subsection{Why the linear student can surpass the nonlinear teacher: metric projection and non-metric residual filtering}
\label{subsec:projection}
At first sight it seems paradoxical that a student trained with squared-error regression on the teacher's pseudo-labels achieves much higher test distance correlation than the teacher itself ($0.81$--$0.85$ versus about $0.40$ on PushT). The key is that the student does not copy the teacher pointwise; it \emph{projects the teacher's prediction field onto a globally shared linear Mahalanobis metric family} (Figure~\ref{fig:mech_concept}(b)).

Work in squared-distance space (for non-degenerate positive distances $q=d^2$, square root is a locally smooth bijection, so geometry is clearest in the squared domain). Define the family of linear quadratic-form functions on pool pairs:
\begin{equation}
\mathcal{Q}_{\mathrm{pool}} = \Big\{ \big(\boldsymbol{\delta}_{ij}^{\top}\boldsymbol{M}\boldsymbol{\delta}_{ij}\big)_{(i,j)\in\mathcal{P}_{\mathrm{pool}}} \;:\; \boldsymbol{M}\in\mathrm{Sym}^d \Big\} \subset \mathbb{R}^{|\mathcal{P}_{\mathrm{pool}}|}.
\end{equation}
$\mathcal{Q}_{\mathrm{pool}}$ is a finite-dimensional linear subspace of $\mathbb{R}^{|\mathcal{P}_{\mathrm{pool}}|}$. The vector of squared teacher pseudo-distances $\hat{\boldsymbol{u}}^{\circ 2} = (\hat{u}_{ij}^2)$ admits the orthogonal decomposition
\begin{equation}
\hat{\boldsymbol{u}}^{\circ 2} = \boldsymbol{Q}(\boldsymbol{M}^\dagger) + \boldsymbol{r}_{\mathrm{nm}}, \qquad \boldsymbol{Q}(\boldsymbol{M}^\dagger)\in\mathcal{Q}_{\mathrm{pool}},\quad \boldsymbol{r}_{\mathrm{nm}} \perp \mathcal{Q}_{\mathrm{pool}} .
\label{eq:decomp}
\end{equation}
By minimizing subset-standardized distance loss toward $\hat{\boldsymbol{u}}$, the student seeks an $\boldsymbol{M}$ whose quadratic-form vector $\boldsymbol{Q}(\boldsymbol{M})$ approximates $\boldsymbol{Q}(\boldsymbol{M}^\dagger)$. The orthogonal projection operator $\Pi_{\mathcal{Q}_{\mathrm{pool}}}$ is non-expansive in Euclidean norm ($\|\Pi_{\mathcal{Q}_{\mathrm{pool}}}\|_2 = 1$), and the perpendicular component $\boldsymbol{r}_{\mathrm{nm}}$ is removed by projection.

The crux is that the removed perpendicular component $\boldsymbol{r}_{\mathrm{nm}}$ carries precisely the teacher's most damaging errors on the test distribution. A nonlinear teacher $g_{\theta_v}(i,j)$ emits a scalar for each pair $(\boldsymbol{s}_i,\boldsymbol{s}_j)$ independently, with no global metric axiom (such as triangle inequality or a single shared metric matrix) constraining its outputs across pairs. Its interpolation error inside the training domain is small, but on novel physical combinations of test frames its local nonlinear extrapolation errors need not obey any global quadratic form; these non-metric artifacts manifest as out-of-domain non-metric residuals $\boldsymbol{r}_{\mathrm{nm}}^{\mathrm{te}}$ that depress direct teacher test correlation. By contrast, the student has a single $192\times192$ matrix $\boldsymbol{M}$ constrained jointly by roughly $3.28\times10^{4}$ pool pairs, and its prediction on any test pair can only be $\sqrt{\boldsymbol{\delta}_{ij}^{\top}\boldsymbol{M}\boldsymbol{\delta}_{ij}}$. It is structurally incapable of reproducing pair-specific non-metric deviations on individual test pairs. Moreover, labeled ground-truth anchoring $\ell_{\mathrm{sup}}$ and Frobenius shrinkage $\|\boldsymbol{W}\|_F^2$ anchor $\boldsymbol{M}$ near true physical directions and the initial metric.

Two measurable quantities test the premises of this explanation:
\begin{itemize}
    \item \textbf{Teacher pool pseudo-labels must be dominated by a global linear metric component.} Section~\ref{sec:teacher_diag} shows that on PushT pool pairs, ridge regression ($\alpha=10$) predicting teacher pool pseudo-distances $\hat{u}$ from squared feature-coordinate differences $(h_{id}-h_{jd})^2$ attains a squared Pearson correlation of $r^2=0.980$--$0.981$ between predictions and $\hat{u}$. Although the internal teacher network is nonlinear, the dominant component of its output is already close to a global Mahalanobis metric: projecting onto the linear metric family discards little useful structure (about $2\%$ in explained variance terms) while filtering out substantial extrapolation noise.
    \item \textbf{Projection filtering helps only when the teacher's global metric component is itself not systematically biased.} If an external source encoder's overall metric template is misaligned with physical truth, its best quadratic approximation $\boldsymbol{M}^\dagger$ inherits that bias, which linear projection faithfully preserves. This explains why external-source distillation performs poorly: external frozen encoders were never trained on target physical distances, so their global metric templates are misaligned with physical distance; even when the linear student fits them closely, test correlation stays below or near the uncalibrated backbone ($0.7256$ for external-source mean versus $0.7416$ for the backbone in Table~\ref{tab:main_sp}). Internal source construction is distinguished by training its teacher directly on target physical ground-truth distances.
\end{itemize}

\subsection{A bias--variance view: matching student capacity to teacher noise}
\label{subsec:biasvar}
Linear students can filter teacher noise, but they are not guaranteed to beat nonlinear students for every teacher quality. Write the teacher pseudo-distance field as $\hat{u} = f^* + \eta$, where $f^*$ is the ideal conditional-mean physical distance field and $\eta$ is teacher residual (combining random error and local nonlinear bias). For a student hypothesis class $\mathcal{H}$ (such as linear residual class $\mathcal{H}_{\mathrm{lin}}$ or residual MLP class $\mathcal{H}_{\mathrm{mlp}}$) with effective sample size $M_{\mathrm{eff}}$, expected generalization error scales as
\begin{equation}
\mathbb{E}\big[\mathrm{Err}_{\mathrm{pool/te}}(\hat f)\big] \;\approx\; \underbrace{\big\|\Pi_{\mathcal{H}}f^* - f^*\big\|^2}_{\text{approximation bias }B(\mathcal{H})} \;+\; \underbrace{\frac{\sigma_\eta^2 \cdot \mathrm{df}_{\mathrm{eff}}(\mathcal{H})}{M_{\mathrm{eff}}}}_{\text{pseudo-label noise transfer variance }V(\mathcal{H},\sigma_\eta)} \;+\; \sigma_{\mathrm{base}}^2 ,
\label{eq:bias_var}
\end{equation}
where $\sigma_\eta^2$ is teacher pseudo-label residual variance on the pool (under standardized pseudo-labels and approximately uncorrelated errors, $\sigma_\eta^2$ moves with $1-\rho_{\mathrm{pool}}^2$), $\mathrm{df}_{\mathrm{eff}}(\mathcal{H})$ is the effective degrees of freedom of the student class (nonlinear layers and hidden units give an MLP student substantially larger effective capacity than a near-low-rank linear residual map), and $V$ is test fluctuation induced by teacher noise absorbed by the student.

Equation~\eqref{eq:bias_var} yields a unified condition:
\begin{itemize}
    \item When the teacher is very accurate ($\sigma_\eta^2$ small, e.g., PushT teacher pool Spearman $0.96$--$0.99$), variance $V$ is strongly compressed and capacity differences shrink; when approximation error dominates, a nonlinear student can even hold a slight edge, and extra smoothing from two-mode averaging brings limited additional benefit.
    \item When teacher error is large ($\sigma_\eta^2$ large, e.g., TwoRoom $1\%$ teacher pool Spearman of only $0.375$), a high-capacity MLP student can fit teacher outputs more closely (higher pool correlation with the teacher), but absorbs local teacher errors into its metric and generalizes worse on test pairs. A restricted linear residual map, by contrast, can only retain metric structure shared across many pairs and thus acts as an explicit regularizing noise filter.
\end{itemize}

Combining Sections~\ref{subsec:bottleneck}--\ref{subsec:biasvar}, we derive three experimentally testable predictions:
\begin{itemize}
    \item \textbf{Prediction P1 (low-budget amplification and pseudo-label autonomy).} The lower the label budget, the sharper the anchor subspace bottleneck of Proposition~\ref{prop:subspace}, so the advantage of internal source construction over fixed-hyperparameter pure supervision should be largest at low budgets. Even after removing the labeled anchor loss ($w_{\mathrm{sup}}=0$, training only on pool pseudo-labels), internal pseudo-labels should independently convey geometric information superior to pure supervision at low budgets, while combining synergistically with labeled ground-truth anchoring.
    \item \textbf{Prediction P2 (linear metric projection gain).} When linear-metric fit $r^2$ of teacher pool pseudo-labels approaches $1$ and pool fidelity is high, a linearly distilled student's test distance correlation will substantially exceed the teacher's own direct test-pair distance correlation (``student surpasses teacher direct test'').
    \item \textbf{Prediction P3 (capacity and single-vs-two-source effects reverse with teacher noise).} When teacher pool noise is small (PushT), MLP and linear students should perform similarly, as should single and two-mode mean teachers. When teacher pool noise is large (TwoRoom), the linear student should significantly outperform the MLP student, and two-mode mean teachers should benefit from ensemble variance reduction relative to a single teacher.
\end{itemize}
Section~\ref{sec:results} tests these three predictions with paired experiments and reports both their regimes of validity and their boundaries.

\section{Experimental Setup}

\subsection{Datasets, pretrained backbones, and baselines}
We use the PushT and TwoRoom datasets described in Section~\ref{subsec:data} ($3{,}600$ training frames, $2{,}400$ disjoint test frames) and frozen features from the public pretrained LeWM four-task encoder. The main comparison table is on backbone seed $3073$; cross-backbone generalization across seeds $3072$, $3073$, and $3074$ is reported in Section~\ref{sec:cross_backbone}. Baselines in the main comparison are:
\begin{itemize}
    \item \textbf{Uncalibrated backbone:} no parameter updates; compute $\rho_{\mathrm{pair}}$ directly from Euclidean distances of standardized backbone features $\boldsymbol{h}_i$. Initial $\rho_{\mathrm{pair}}$ is $0.7416$ on PushT and $0.1883$ on TwoRoom.
    \item \textbf{Pure ground-truth distance supervision (pure supervision):} enables only $\ell_{\mathrm{sup}}$ and regularization in Eq.~\eqref{eq:student_total} ($w_{\mathrm{pool}}=0$), with identical student map, number of sampled pairs, epochs, and optimizer. To avoid selecting only weak baselines, we report both weak regularization $\lambda_{\mathrm{reg}}=0.05$ (same as ours) and the strong regularization grid endpoint $\lambda_{\mathrm{reg}}=5.0$, and give the full three-point grid $\{0.05,0.5,5.0\}$ in Appendix Table~\ref{tab:app_reg_none}.
    \item \textbf{External-source mean distillation (external baseline):} uses two other publicly released pretrained LeWM four-task encoder seeds ($3072$ and $3074$ when the target backbone is $3073$) as frozen external sources, averages their standardized pairwise representation distances on the pool as pseudo-labels, and trains the student with exactly our protocol. In cross-backbone validation, external sources are always the other two seeds distinct from the target backbone so weights never overlap.
    \item \textbf{External-source consensus filtering (external DiPat valve baseline):} shares the exact target values and teacher pair with external-source mean distillation, but first standardizes the two sources' pool distances on training calibration pairs and assigns them to four equal-probability quartile bins with standard-normal cutpoints $\{-0.6745,0,0.6745\}$. Only pairs on which both sources fall into the same quartile bin enter the distillation loss; labeled ground-truth anchoring is identical to ours.
\end{itemize}
The choice of external encoders $3072$ and $3074$ follows a complementary source pair selected after observing mode-differentiation phenomena in earlier exploratory work; Section~\ref{sec:limits} discusses the provenance of this choice, whereas internal source construction does not use these external encoders at all and they appear only as baselines. Our internal method uses one identical hyperparameter setting across all budgets and both datasets ($\lambda_{\mathrm{reg}}=0.05$, student learning rate $0.02$, $150$ teacher epochs, $200$ student epochs, teacher learning rate $3\times10^{-3}$), with no per-budget tuning.

\subsection{Evaluation metrics and statistical protocol}
All evaluation is performed on the $2{,}400$ held-out test frames. Primary and auxiliary metrics are:
\begin{enumerate}
    \item \textbf{Test pairwise distance correlation $\rho_{\mathrm{pair}}$ (primary metric):} Spearman rank correlation between student embedding Euclidean distances $\|\boldsymbol{z}_i-\boldsymbol{z}_j\|_2$ and ground-truth physical distances $D_{ij}$ (Eq.~\eqref{eq:gt_dist}) over the $20{,}000$ fixed test pairs. It directly measures how well latent Euclidean distance preserves the ordering of physical proximity, invariant to global scaling and monotone transforms of distance.
    \item \textbf{Mean task physical probe $R^2$:} after standardizing student embeddings of training frames dimension by dimension using training-set statistics, we fit a ridge regression ($\alpha=1.0$) for each physical variable predicting its raw physical value, compute test coefficient of determination $R^2 = 1-\frac{\sum_i(y_i-\hat y_i)^2}{\sum_i(y_i-\bar y_{\mathrm{te}})^2}$, and average across task physical variables (3 position components on PushT, 4 position components on TwoRoom). $R^2<0$ means linear extrapolation error exceeds that of predicting the test-set mean as a constant.
    \item \textbf{Effective rank (erank):} for the distribution $p_l = \sigma_l^2/\sum_m\sigma_m^2$ of squared singular values of the test student embedding matrix, compute $\exp(-\sum_l p_l\ln p_l)$. Effective rank reflects dispersion of embedding energy, not whether pairwise distance directions align with physical truth.
\end{enumerate}
All comparisons are repeated over 10 independent random seeds ($11$ through $20$). At each label budget, methods share the same label mask and labeled-batch sampling sequence. The main results, the three-level pure-supervision regularization grid, and all ablations are run with conditions in the same experimental batch sharing per-seed label masks and training sampling sequences. All reported two-sided $t$-test statistics and $p$-values are paired $t$-tests on per-seed differences over the same 10 seeds (9 degrees of freedom); standard deviations are sample standard deviations with $n-1$ degrees of freedom, and comparison directions are stated explicitly. Boldface in tables consistently marks the highest mean among comparable deployable methods in a column (offline oracle references are not bolded); a highest mean is never equated with statistical significance. Experiments ran on NVIDIA A100 (80GB) GPUs. Downstream closed-loop planning uses LeWM's official SADL evaluation protocol \cite{sun2026sadl}; cost definitions, fixed hyperparameters, and strict episode-level pairing are given in Section~\ref{subsec:planning_cem}.

\section{Results: Validating Internal Relation Source Calibration}
\label{sec:results}

\subsection{Main results: consistent gains at low labels over pure supervision and external templates}
\label{sec:main_res}

\begin{table}[t]
\centering
\caption{Spearman correlation $\rho_{\mathrm{pair}}$ between test-pair latent distances and physical ground-truth distances $D_{ij}$ (mean $\pm$ sample standard deviation over 10 seeds $11$--$20$). All trained methods share the same label masks and training sampling protocol. Bold marks the highest mean among comparable deployable methods in each column (the zero-training uncalibrated backbone is not eligible); highest mean does not imply statistical significance (paired $t$-tests in the text).}
\label{tab:main_sp}
\resizebox{\textwidth}{!}{%
\small
\setlength{\tabcolsep}{4pt}
\begin{tabular}{lccccc}
\toprule
 & \multicolumn{3}{c}{PushT label budget} & \multicolumn{2}{c}{TwoRoom label budget} \\
\cmidrule(lr){2-4}\cmidrule(lr){5-6}
 & 1\% & 2\% & 5\% & 1\% & 5\% \\
\midrule
Uncalibrated backbone (no training) & 0.7416 & 0.7416 & 0.7416 & 0.1883 & 0.1883 \\
Pure supervision ($\lambda_{\mathrm{reg}}=0.05$) & 0.7575\,$\pm$\,0.038 & 0.7946\,$\pm$\,0.024 & 0.8259\,$\pm$\,0.021 & 0.2772\,$\pm$\,0.122 & 0.5953\,$\pm$\,0.010 \\
Pure supervision ($\lambda_{\mathrm{reg}}=5.0$) & 0.7947\,$\pm$\,0.026 & 0.8057\,$\pm$\,0.023 & 0.8225\,$\pm$\,0.014 & \best{0.3992\,$\pm$\,0.062} & 0.5508\,$\pm$\,0.016 \\
External source mean distillation & 0.7256\,$\pm$\,0.041 & 0.7460\,$\pm$\,0.041 & 0.7859\,$\pm$\,0.022 & 0.3509\,$\pm$\,0.029 & 0.4880\,$\pm$\,0.013 \\
External source consensus filtering & 0.7295\,$\pm$\,0.033 & 0.7500\,$\pm$\,0.037 & 0.7997\,$\pm$\,0.022 & 0.3658\,$\pm$\,0.029 & 0.5166\,$\pm$\,0.012 \\
Internal relation source (ours) & \best{0.8098\,$\pm$\,0.031} & \best{0.8292\,$\pm$\,0.031} & \best{0.8408\,$\pm$\,0.008} & 0.3907\,$\pm$\,0.102 & \best{0.5975\,$\pm$\,0.012} \\
\bottomrule
\end{tabular}
}%
\end{table}

\begin{table}[t]
\centering
\caption{Auxiliary geometry metrics: mean task probe $R^2$ (higher is more linearly decodable) and effective rank $\mathrm{erank}$ of test embeddings (measures energy dispersion, not physical alignment). The uncalibrated backbone is a deterministic zero-training reference; other entries are mean $\pm$ sample standard deviation over 10 seeds. This table is descriptive and no values are bolded.}
\label{tab:geom_aux}
\resizebox{\textwidth}{!}{%
\small
\setlength{\tabcolsep}{3pt}
\begin{tabular}{lccccccccc}
\toprule
Method & \multicolumn{5}{c}{Mean task probe $R^2$} & \multicolumn{4}{c}{Effective rank $\mathrm{erank}$} \\
\cmidrule(lr){2-6}\cmidrule(lr){7-10}
 & PushT $1\%$ & PushT $2\%$ & PushT $5\%$ & TwoRoom $1\%$ & TwoRoom $5\%$ & PushT $1\%$ & PushT $5\%$ & TwoRoom $1\%$ & TwoRoom $5\%$ \\
\midrule
Uncalibrated backbone & 0.8001 & 0.8001 & 0.8001 & 0.4745 & 0.4745 & 7.98 & 7.98 & 18.75 & 18.75 \\
Pure supervision ($\lambda_{\mathrm{reg}}=0.05$) & 0.7571\,$\pm$\,0.0220 & 0.7420\,$\pm$\,0.0266 & 0.7334\,$\pm$\,0.0379 & 0.4736\,$\pm$\,0.0014 & 0.4745\,$\pm$\,0.0005 & 3.44\,$\pm$\,0.40 & 3.49\,$\pm$\,0.56 & 5.07\,$\pm$\,1.46 & 5.61\,$\pm$\,0.53 \\
Pure supervision ($\lambda_{\mathrm{reg}}=5.0$) & 0.7852\,$\pm$\,0.0042 & 0.7791\,$\pm$\,0.0050 & 0.7765\,$\pm$\,0.0032 & 0.4731\,$\pm$\,0.0004 & 0.4733\,$\pm$\,0.0002 & 6.47\,$\pm$\,0.55 & 6.35\,$\pm$\,0.19 & 12.77\,$\pm$\,0.85 & 12.06\,$\pm$\,0.44 \\
External source mean & 0.7796\,$\pm$\,0.0277 & 0.7908\,$\pm$\,0.0183 & 0.7807\,$\pm$\,0.0366 & 0.4733\,$\pm$\,0.0017 & 0.4785\,$\pm$\,0.0007 & 5.50\,$\pm$\,0.41 & 5.75\,$\pm$\,0.49 & 16.17\,$\pm$\,0.60 & 15.38\,$\pm$\,0.35 \\
External source consensus & 0.7714\,$\pm$\,0.0361 & 0.7842\,$\pm$\,0.0170 & 0.7928\,$\pm$\,0.0265 & 0.4732\,$\pm$\,0.0018 & 0.4778\,$\pm$\,0.0007 & 5.16\,$\pm$\,0.42 & 5.54\,$\pm$\,0.56 & 15.52\,$\pm$\,0.73 & 14.48\,$\pm$\,0.34 \\
Internal relation source (ours) & 0.7362\,$\pm$\,0.0249 & 0.7237\,$\pm$\,0.0211 & 0.7261\,$\pm$\,0.0319 & 0.4699\,$\pm$\,0.0012 & 0.4723\,$\pm$\,0.0008 & 4.08\,$\pm$\,0.60 & 3.46\,$\pm$\,0.38 & 8.37\,$\pm$\,0.84 & 5.91\,$\pm$\,0.44 \\
\bottomrule
\end{tabular}
}%
\end{table}

\begin{figure}[t]
\centering
\includegraphics[width=\textwidth]{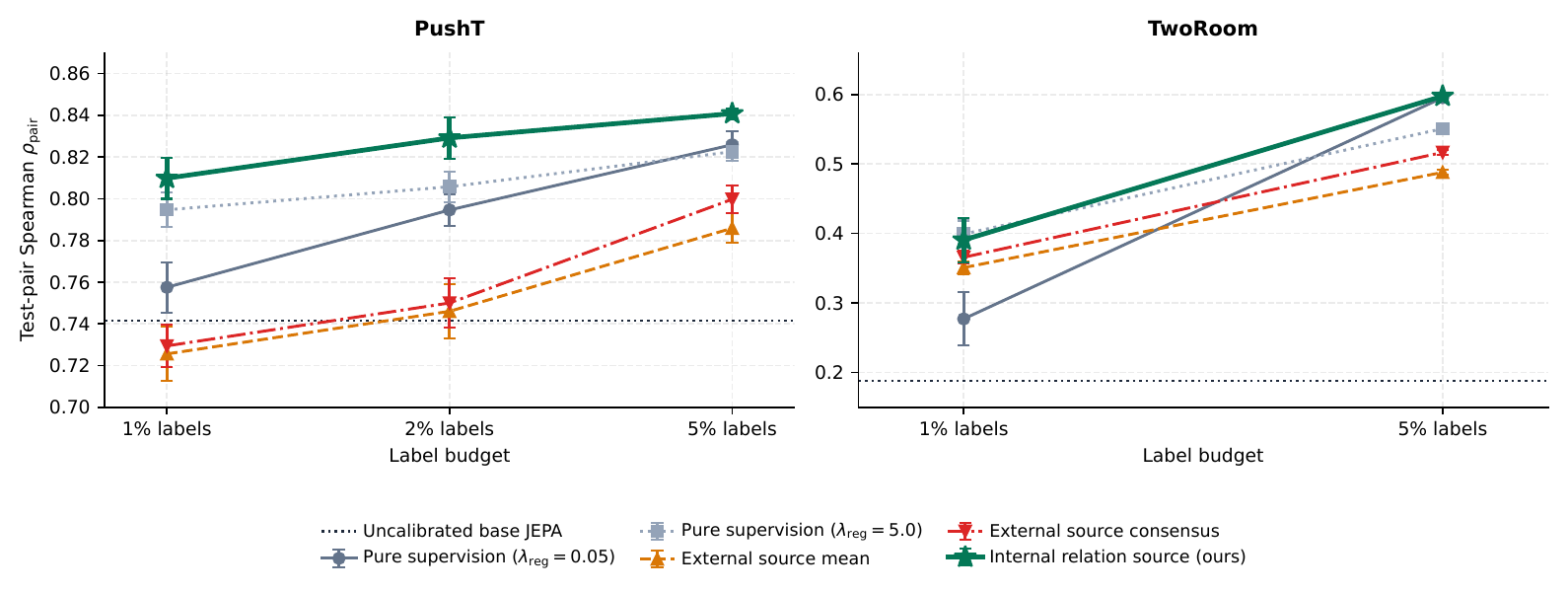}
\caption{Test pairwise distance correlation $\rho_{\mathrm{pair}}$ across label budgets on PushT and TwoRoom. Error bars denote the standard error of the mean (SEM) over 10 seeds. Internal relation source construction (``Internal relation source (ours)'') stays above pure supervision (both weak and strong fixed regularization) and external-source distillation at all three PushT budgets and at the low TwoRoom budget; on TwoRoom $5\%$ it matches weak-regularization pure supervision.}
\label{fig:main_sp}
\end{figure}

Table~\ref{tab:main_sp} and Figure~\ref{fig:main_sp} report the main results. Under \emph{the same fixed regularization $\lambda_{\mathrm{reg}}=0.05$}, internal relation source construction achieves higher mean $\rho_{\mathrm{pair}}$ than pure supervision in all five dataset--budget combinations.
\begin{itemize}
    \item On PushT, at $1\%$, $2\%$, and $5\%$ label budgets internal source construction reaches $0.8098\pm0.031$, $0.8292\pm0.031$, and $0.8408\pm0.008$, compared with $0.7575$, $0.7946$, and $0.8259$ for pure supervision. Paired differences are $+0.0523$ ($t=5.51$, $p=3.7\times10^{-4}$, $10/10$ seeds better), $+0.0345$ ($t=5.76$, $p=2.7\times10^{-4}$, $10/10$ seeds better), and $+0.0149$ ($t=2.31$, $p=0.046$, $8/10$ seeds better). The fewer the labels, the tighter the subspace constraint on pure supervision and the larger the relative gain of internal source construction, directly supporting the first half of prediction \textbf{P1}.
    \item On TwoRoom at $1\%$ labels, internal source construction reaches $0.3907\pm0.102$ versus $0.2772\pm0.122$ for pure supervision ($+0.1135$, $t=3.50$, $p=0.0067$, $10/10$ seeds better), and lifts worst-seed performance out of the near-uncalibrated regime: its lowest of 10 test correlations is $0.2415$, whereas pure supervision drops to $0.107$ (well below the initial $0.188$). At $5\%$ labels, more anchors suffice for pure supervision to learn the geometry ($0.5953$), and our $0.5975$ is statistically tied ($+0.0022$, $t=0.74$, $p=0.48$). This matches Proposition~\ref{prop:subspace}: the benefit of internal source construction addresses anchor starvation at very low labels rather than claiming large margins over sufficient ground-truth supervision at higher budgets.
\end{itemize}

\begin{figure}[t]
\centering
\includegraphics[width=\textwidth]{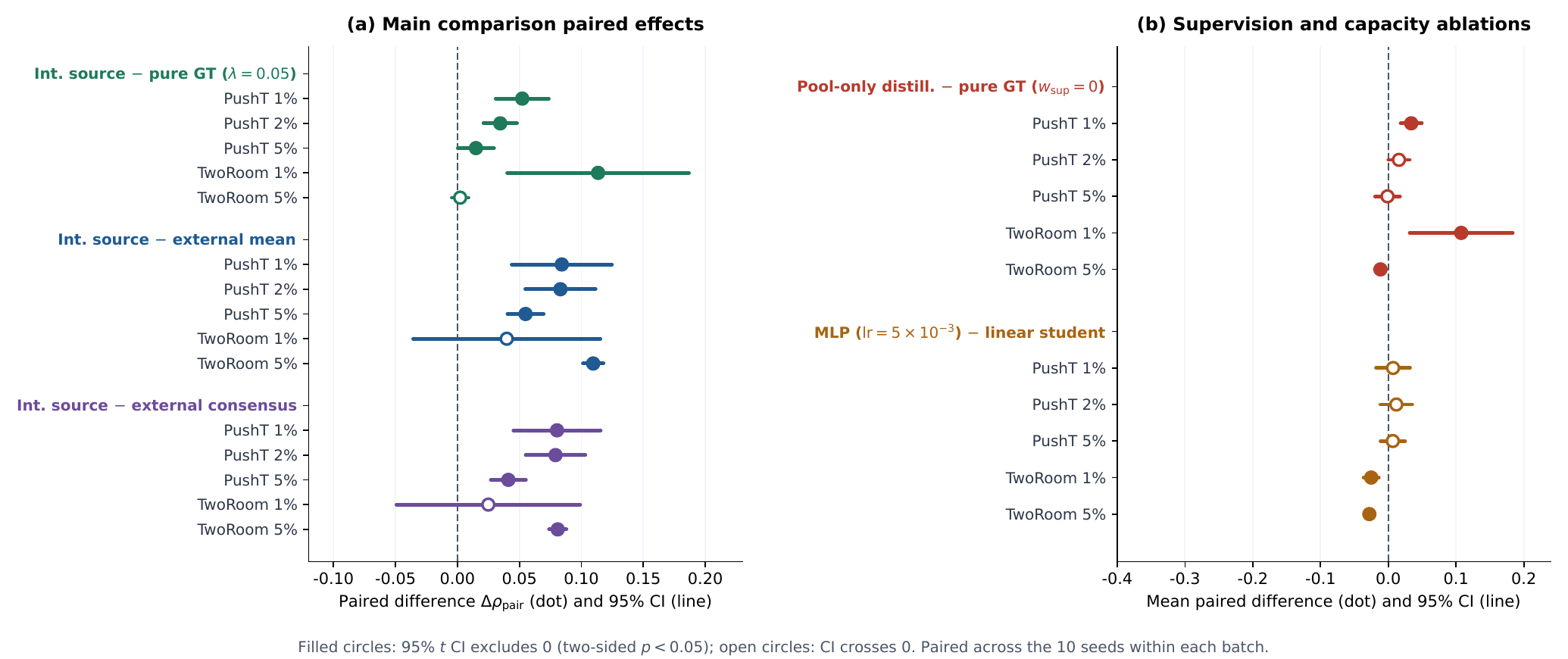}
\caption{Forest plot of paired effect sizes for main comparisons and mechanism ablations (mean paired difference and $95\%$ $t$ confidence interval over 10 seeds). (a) Paired differences of internal source construction minus three baseline families; (b) paired differences of pure pseudo-label distillation minus pure supervision, and MLP minus linear students. Filled circles indicate $95\%$ intervals excluding $0$; open circles indicate intervals crossing $0$.}
\label{fig:forest_ci}
\end{figure}

Figure~\ref{fig:forest_ci}(a) displays $95\%$ confidence intervals of paired differences, separating highest-mean rankings from statistical significance. Relative to same-regularization pure supervision, confidence intervals lie clearly above zero on PushT $1\%$, PushT $2\%$, and TwoRoom $1\%$ (respectively $[+0.031,+0.074]$, $[+0.021,+0.048]$, $[+0.040,+0.187]$); on PushT $5\%$ the lower bound barely clears zero ($[+0.0003,+0.030]$, $p=0.046$), while on TwoRoom $5\%$ it crosses zero. Against external-source mean distillation and external consensus filtering, confidence intervals lie entirely above zero on all three PushT budgets and on TwoRoom $5\%$, crossing zero only on TwoRoom $1\%$. Thus the advantage over external sources is statistically significant in four of five budgets, not merely a small mean edge.

Comparing \emph{external-source template distillation}, external-source mean ($0.7256$) is even below the uncalibrated backbone on PushT ($0.7416$), and external consensus filtering, though better, still lags clearly. Internal source construction beats external-source mean by $+0.0842$ ($t=4.71$, $p=0.0011$), $+0.0831$ ($t=6.62$, $p<10^{-4}$), and $+0.0550$ ($t=8.51$, $p<10^{-4}$) on PushT $1\%$--$5\%$, winning on all $10/10$ seeds in each budget; paired $t$-statistics against external consensus filtering are $5.16$, $7.43$, and $6.56$ (also $10/10$ seeds better). On TwoRoom $5\%$, margins over external-source mean and external consensus filtering reach $+0.1095$ ($t=29.80$) and $+0.0809$ ($t=26.01$). On TwoRoom $1\%$, differences from external-source mean ($0.3509$) and external consensus filtering ($0.3658$) are not significant ($t=1.19$ and $0.76$): external sources provide useful relative positional structure on TwoRoom, whereas internal teacher pool fidelity at $1\%$ labels ($0.375$) remains limited by label scarcity. Overall, internal sources are more reliable than external templates because internal teachers learn directly from physical ground-truth distances, removing systematic template bias at the source.

Next we test whether pure supervision's deficit stems from an unfortunate regularization choice. Table~\ref{tab:main_sp} reports strong regularization $\lambda_{\mathrm{reg}}=5.0$, and Appendix Table~\ref{tab:app_reg_none} gives the full $\lambda_{\mathrm{reg}}\in\{0.05,\,0.5,\,5.0\}$ grid; all three grid levels and our method come from the same main batch with shared per-seed label masks. Below we uniformly report paired $t$-tests of ``internal source construction minus the corresponding pure supervision'' within that batch. Taking the per-budget maximum mean across the three grid levels gives pure supervision best means of $0.7947/0.8057/0.8259$ on PushT and $0.3992/0.5953$ on TwoRoom. With a single fixed setting ($\lambda_{\mathrm{reg}}=0.05$), our PushT means $0.8098/0.8292/0.8408$ all strictly exceed those per-budget best means. Against pure supervision with $\lambda_{\mathrm{reg}}=5.0$, paired differences on PushT are $+0.0151$, $+0.0234$, and $+0.0183$ ($t=1.86,\,3.78,\,3.37$; $p=0.096$, $0.004$, $0.008$): significant at $2\%$ and $5\%$, positive but not significant at $0.05$ level at $1\%$. Against $\lambda_{\mathrm{reg}}=0.5$ (PushT means $0.7808/0.7880/0.8068$), paired differences are $+0.0290$, $+0.0412$, and $+0.0340$ ($t=2.29,\,7.76,\,5.66$; $p=0.048$, $2.8\times10^{-5}$, $0.0003$). On TwoRoom at $5\%$, our mean $0.5975$ exceeds all three pure supervision levels ($0.5953/0.5897/0.5508$), beating $\lambda_{\mathrm{reg}}=5.0$ by $+0.0468$ ($t=9.89$, $p=3.9\times10^{-6}$) and tying $\lambda_{\mathrm{reg}}=0.05$ ($p=0.48$). At TwoRoom $1\%$, our mean $0.3907$ is slightly below $\lambda_{\mathrm{reg}}=5.0$ ($0.3992$; paired difference $-0.0085$, $t=-0.30$, $p=0.77$, statistically indistinguishable), above $\lambda_{\mathrm{reg}}=0.05$ ($p=0.0067$), and not significantly different from $\lambda_{\mathrm{reg}}=0.5$ ($0.3541$; $t=1.49$, $p=0.17$). In sum, with one fixed hyperparameter our method's mean strictly exceeds the per-budget regularization-grid best mean in four of five dataset--budget combinations (2 of 3 PushT cells paired-significant) and ties the grid best on TwoRoom $1\%$.

Table~\ref{tab:geom_aux} reports auxiliary probe and effective-rank metrics. Notably, internal source construction improves $\rho_{\mathrm{pair}}$ substantially without increasing mean task probe $R^2$ (PushT $1\%$ probe $R^2$ is $0.7362$, below $0.7571$ for pure supervision and $0.8001$ for the uncalibrated backbone). This again confirms the dissociation between coordinate-wise linear readability and Euclidean distance geometry noted in Section~\ref{subsec:motivation}: the student learns metric rotations and reweightings that align pairwise Euclidean norms with composite physical distance, rather than decoding individual coordinate axes more linearly. Pure supervision at $\lambda=0.05$ compresses effective rank from $7.98$ to $3.44$ (over-concentrating energy in a few supervised directions); our method preserves higher effective rank than weak-regularization pure supervision on PushT $1\%$ and TwoRoom $1\%$ ($4.08$ versus $3.44$, and $8.37$ versus $5.07$), though its effective rank remains lower than external-source methods. Effective rank by itself is neither good nor bad; directional alignment is what matters. Negative probe $R^2$ on non-target variables is analyzed in Section~\ref{subsec:r2_detail}.

\subsection{Teacher pseudo-label quality and the ``student surpasses teacher direct test'' phenomenon (testing P2)}
\label{sec:teacher_diag}

\begin{table}[t]
\centering
\caption{Pseudo-label diagnostics of the internal two-mode relation teacher (mean over 10 seeds in every cell). The first three numeric columns are Spearman correlations $\rho_{\mathrm{sp}}$: pool correlation is computed on candidate pool pairs with both endpoints in the unlabeled training frames; direct test correlation is the frozen teacher applied directly to test pairs. The last column $r^2$ is the squared Pearson correlation between $\hat{u}$ and its ridge-regression prediction ($\alpha=10$) from squared coordinate differences $(h_{id}-h_{jd})^2$, measuring consistency with a global diagonal quadratic metric.}
\label{tab:teacher_diag}
\resizebox{\textwidth}{!}{%
\small
\setlength{\tabcolsep}{5pt}
\begin{tabular}{lccccc}
\toprule
Task & Budget & Teacher pool $\rho_{\mathrm{sp}}$ & Teacher direct test $\rho_{\mathrm{sp}}$ & Backbone pool $\rho_{\mathrm{sp}}$ & Linear metric $r^2$ \\
\midrule
PushT & 1\% & 0.9644 & 0.4019 & 0.4090 & 0.9800 \\
 & 2\% & 0.9848 & 0.4131 & 0.4068 & 0.9812 \\
 & 5\% & 0.9933 & 0.4155 & 0.4067 & 0.9797 \\
\midrule
TwoRoom & 1\% & 0.3751 & 0.0663 & 0.1874 & 0.7128 \\
 & 5\% & 0.6275 & 0.1034 & 0.1829 & 0.7071 \\
\bottomrule
\end{tabular}
}%
\end{table}

Table~\ref{tab:teacher_diag} contains the central diagnostic numbers for our mechanism. On PushT, internal teacher pseudo-distances on pool pairs whose endpoints never received labels correlate with true physical distances at Spearman $0.9644$, $0.9848$, and $0.9933$, whereas untrained backbone Euclidean distance on the same pool pairs is only about $0.409$. The internal teacher has not memorized the $36$ anchors: it propagates physical distance structure across the unlabeled training manifold, supplying the fidelity premise for predictions P1 and P2. By comparison, TwoRoom teacher pool correlation is $0.3751$ ($1\%$) and $0.6275$ ($5\%$), which bounds how accurately its distilled student can reconstruct the relation field.

\begin{figure}[t]
\centering
\includegraphics[width=\textwidth]{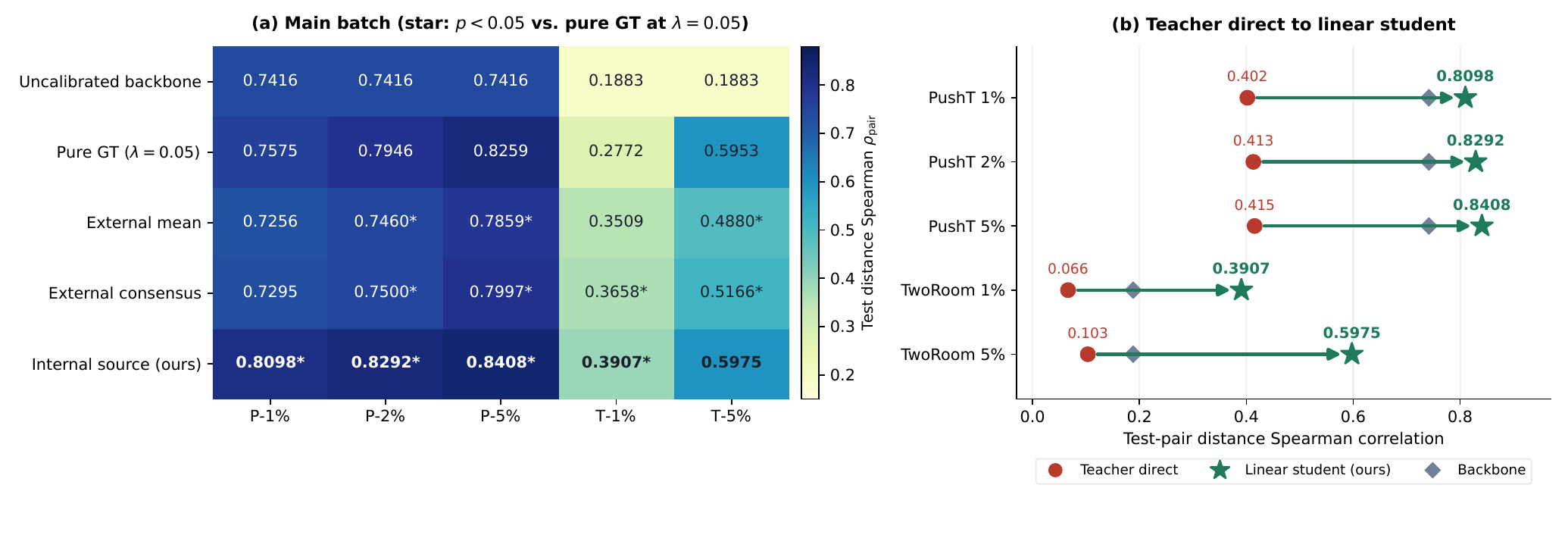}
\caption{(a) Heatmap of test pairwise distance correlation across budgets for conditions in the main batch (horizontal-axis labels $\mathrm{P}$ and $\mathrm{T}$ denote PushT and TwoRoom; every cell comes from the same main batch. An asterisk marks a paired difference from pure supervision at $\lambda_{\mathrm{reg}}=0.05$ significant at $p<0.05$ within the column; color and sign indicate direction, and the external-source significant differences on PushT are negative). (b) Test pairwise distance correlation of direct teacher predictions versus the distilled linear student: uncalibrated backbone is marked with diamonds, and line segments connect mean teacher direct-test correlation to mean linear-student correlation.}
\label{fig:heat_dumbbell}
\end{figure}

\begin{figure}[t]
\centering
\includegraphics[width=\textwidth]{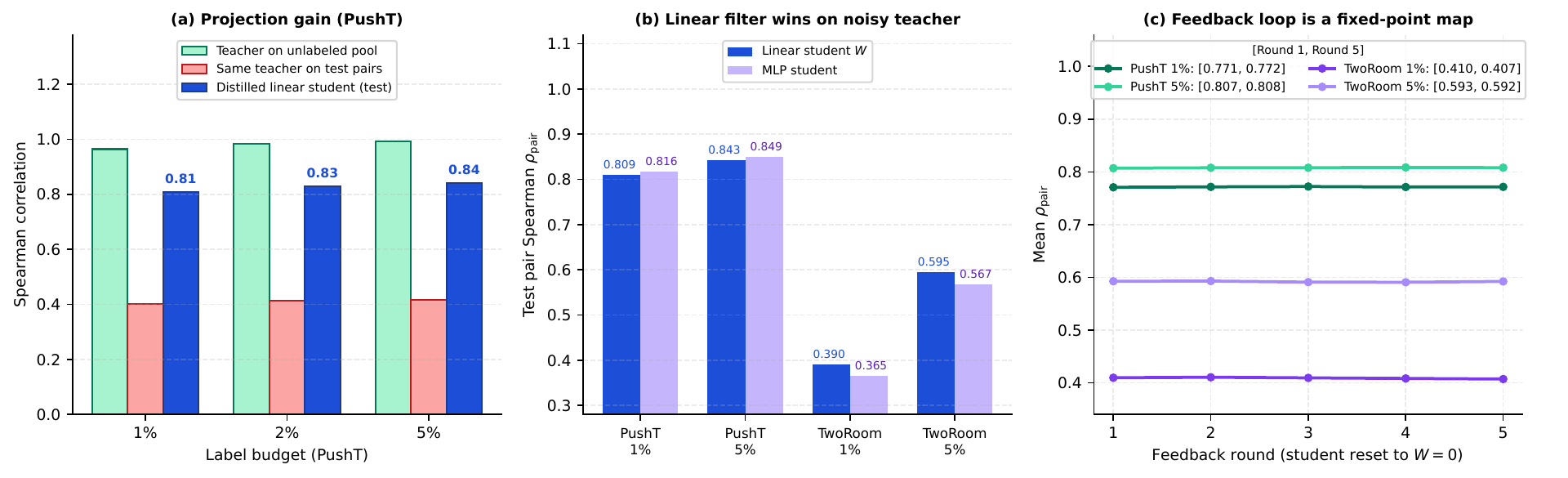}
\caption{Three lines of mechanism evidence. (a) Internal teachers are highly accurate on the unlabeled pool yet degrade sharply on direct test extrapolation, whereas the distilled linear student achieves far higher test distance correlation than teacher direct test predictions. (b) Student-capacity comparison: linear students consistently outperform MLP students on TwoRoom and match them on PushT. (c) Trajectories of student test correlation across 5 pseudo-label feedback rounds when the student is re-initialized from $W=0$ at every round (legend brackets give round-1 to round-5 means): test correlation remains essentially flat, indicating fixed-point contraction of continuous self-labeling rather than bootstrap amplification.}
\label{fig:mechanism}
\end{figure}

Even more telling is column 4: applying the same frozen teacher directly to test frame pairs gives Spearman correlation of only $0.4019$--$0.4155$ on PushT ($0.0663$ and $0.1034$ on TwoRoom), whereas the distilled linear student reaches $0.8098$--$0.8408$ on PushT ($0.3907$ and $0.5975$ on TwoRoom). Figure~\ref{fig:mechanism}(a) visualizes this gap. The result strongly supports the metric projection account (prediction P2):
\begin{enumerate}
    \item The squared Pearson correlation between teacher pool pseudo-distances and their ridge-regression fit from squared coordinate differences $(h_{id}-h_{jd})^2$ is $r^2 = 0.980$--$0.981$ (last column of Table~\ref{tab:teacher_diag}), showing that an overwhelming dominant component of teacher pool output is consistent with a global quadratic metric;
    \item When the teacher leaves the training domain to predict test pairs by unconstrained pairwise nonlinear extrapolation, non-metric residuals that violate global metric structure amplify test error and drive direct test correlation down to about $0.40$;
    \item By fitting pool pseudo-labels with one globally shared $\boldsymbol{M}$, the student automatically discards non-metric residuals orthogonal to the linear metric family, while labeled ground-truth anchoring and the initial identity-metric shrinkage prior stabilize global scale, recovering $0.81$--$0.84$ physical distance ordering on test pairs.
\end{enumerate}
TwoRoom is consistent with the same logic: with linear-metric fit $r^2$ of only about $0.71$ and lower pool fidelity (especially at $1\%$ labels), the teacher's own global metric component already contains substantial noise, so the student ($0.391/0.598$), though far above teacher direct test correlation ($0.066/0.103$), does not reach PushT's absolute level. Figure~\ref{fig:heat_dumbbell} summarizes both lines of evidence: panel (a) shows a heatmap of the five conditions in the same main batch, where internal source construction combines the highest mean with positive significance on the four low-to-mid budget cells; panel (b) uses dumbbell connectors to trace the jump from teacher direct test correlation (red dots) to the linear student (stars), crossing the uncalibrated backbone (diamonds) on all three PushT budgets.

\subsection{Ablations on source construction and information provenance}
\label{sec:src_ablation}

\begin{table}[t]
\centering
\caption{Test distance correlation $\rho_{\mathrm{pair}}$ in the source-construction ablation (mean $\pm$ sample standard deviation over 10 seeds within one batch). Excluding the italicized offline pool ground-truth oracle (not deployable, not eligible for bolding), bold marks the highest mean in each column (highest mean does not imply significance; paired $t$-tests and comparison directions against the default dual-mode teacher are reported in the text).}
\label{tab:ablation_source}
\resizebox{\textwidth}{!}{%
\small
\setlength{\tabcolsep}{3.2pt}
\begin{tabular}{lccccc}
\toprule
Source construction & \multicolumn{3}{c}{PushT label budget} & \multicolumn{2}{c}{TwoRoom label budget} \\
\cmidrule(lr){2-4}\cmidrule(lr){5-6}
 & 1\% & 2\% & 5\% & 1\% & 5\% \\
\midrule
Direct distillation of backbone Euclidean distance & 0.7123\,$\pm$\,0.038 & 0.7385\,$\pm$\,0.052 & 0.7848\,$\pm$\,0.023 & 0.3350\,$\pm$\,0.025 & 0.4801\,$\pm$\,0.012 \\
Linear diagonal Mahalanobis teacher & 0.7493\,$\pm$\,0.053 & 0.7727\,$\pm$\,0.040 & 0.7993\,$\pm$\,0.032 & \best{0.3900\,$\pm$\,0.048} & 0.5237\,$\pm$\,0.014 \\
Nonlinear teacher on external features & 0.8077\,$\pm$\,0.040 & 0.8366\,$\pm$\,0.028 & \best{0.8571\,$\pm$\,0.010} & 0.3787\,$\pm$\,0.079 & 0.5949\,$\pm$\,0.011 \\
Internal two-mode teacher (default) & 0.8094\,$\pm$\,0.027 & 0.8317\,$\pm$\,0.033 & 0.8427\,$\pm$\,0.012 & 0.3899\,$\pm$\,0.103 & \best{0.5954\,$\pm$\,0.011} \\
Capacity-matched single-teacher (full input) & \best{0.8184\,$\pm$\,0.030} & \best{0.8391\,$\pm$\,0.025} & 0.8532\,$\pm$\,0.019 & 0.3723\,$\pm$\,0.101 & 0.5896\,$\pm$\,0.013 \\
\textit{Pool ground-truth oracle (offline reference)} & \textit{0.8531\,$\pm$\,0.022} & \textit{0.8586\,$\pm$\,0.026} & \textit{0.8669\,$\pm$\,0.017} & \textit{0.6081\,$\pm$\,0.008} & \textit{0.6204\,$\pm$\,0.003} \\
\bottomrule
\end{tabular}
}%
\end{table}

Table~\ref{tab:ablation_source} decomposes internal relation source construction along key design dimensions (all conditions in this table run in one ablation batch whose default means differ by at most $0.002$ from Table~\ref{tab:main_sp}; all paired $t$-values below are computed within that ablation batch).

First, \textbf{the internal teacher relies on physical ground-truth supervision, not unsupervised self-distillation.} Directly distilling backbone Euclidean distances without training a teacher yields only $0.712$--$0.785$ on PushT, below the uncalibrated backbone ($0.7416$) at the lowest budget. What makes distillation effective is therefore not generic smoothing from re-evaluating distances on an unlabeled pool, but a relation function reweighted by ground-truth physical distances on labeled pairs.

Second, \textbf{nonlinear capacity in the teacher helps when geometric misalignment is large and pool fidelity is high, but is bottlenecked by teacher pool accuracy.} Replacing the teacher with a diagonal Mahalanobis teacher (learning $192$ positive coordinate scaling weights and fitting labeled truth with diagonally weighted Euclidean distance) lowers pool pseudo-label accuracy on PushT to $0.873$--$0.903$ (versus $0.964$--$0.993$ for nonlinear teachers), and student scores drop significantly to $0.7493/0.7727/0.7993$: paired differences of linear minus default two-mode teacher are $-0.060$, $-0.059$, and $-0.043$ ($t=-3.59,\,-5.22,\,-3.47$; $p=0.006$, $0.0005$, $0.007$). On TwoRoom $1\%$, however, both linear and nonlinear teachers have low pool fidelity ($0.366$ versus $0.375$) and their students tie ($0.3900$ versus $0.3899$, $t\approx0$). By TwoRoom $5\%$, nonlinear teacher pool fidelity rises to $0.628$ (versus $0.461$ for the linear teacher), and its distilled student leads by $+0.0717$ (nonlinear minus linear paired $t=25.35$, $p=1.1\times10^{-9}$). Nonlinearity in the teacher helps precisely insofar as it fits the true physical distance field more accurately on the pool, not simply because the network is less linear.

Third, \textbf{constructing the source strictly in the student's own feature coordinate system is not a necessary condition.} We also tested a teacher whose inputs are entirely replaced by features from external encoder seed $3072$, keeping network structure, training steps, and ground-truth supervision identical. Computing ``external-feature teacher minus default internal teacher'', PushT $1\%$ and $2\%$ paired differences are $-0.0018$ and $+0.0050$ ($t=-0.21,\,0.70$; $p=0.84$, $0.50$), statistically tied; at PushT $5\%$ the external-feature teacher mean is slightly but significantly higher ($0.8571$ versus $0.8427$, difference $+0.0145$, $t=3.41$, $p=0.008$); on TwoRoom it does not exceed the internal teacher (differences $-0.0113$ and $-0.0005$, $p=0.37$ and $0.77$). The active mechanism is therefore training a nonlinear relation field on labeled physical distances and projecting it through distillation, not a privileged or exclusive input feature space. Using the student's own features is advantageous because teacher and student share the coordinate system to be calibrated and no additional pretrained model is needed at all.

Fourth, \textbf{two-mode half-space splitting is an implementation choice inherited from DiPat's mode differentiation, not the sole source of gain.} The last non-oracle row of Table~\ref{tab:ablation_source} evaluates a parameter-matched single-relation MLP teacher (reading a $384$-dimensional symmetric pair input of all $192$ features without half-space splitting, about $230{,}000$ parameters). Paired statistics of ``single-relation teacher minus two-mode teacher'' in the same batch give PushT differences of $+0.0090$, $+0.0075$, and $+0.0106$ ($t=1.33,\,1.45,\,2.66$; $p=0.22$, $0.18$, $0.026$), with slightly higher means ($0.8184$, $0.8391$, $0.8532$) and significance at $5\%$. On TwoRoom the differences are $-0.0176$ and $-0.0057$ ($t=-1.87,\,-2.59$; $p=0.095$, $0.029$), favoring the two-mode mean teacher, significantly so at $5\%$. This mirrors the bias--variance account at the teacher level: when PushT teacher noise is very small (pool Spearman $0.97$--$0.99$), a full-input single teacher fits local physical geometry more finely; when TwoRoom teacher residuals are noisy, averaging two independent half-space predictors lowers variance. Half-space splitting is thus not required for internal source construction gains. We retain two-mode averaging as the default mainly for its continuity with DiPat's multi-mode formulation and its stability under noisy TwoRoom teachers, while the single-relation teacher stands as a simpler variant with higher means on PushT. Our core mechanistic claim concerns \emph{internal relation source construction itself}; orthogonal half-space splitting is a replaceable implementation detail.

Finally, the italicized \emph{pool ground-truth oracle} row distills students directly on true physical distances $D_{ij}$ of unlabeled pool pairs (permitted only as an offline diagnostic and unavailable to any deployable method). This oracle reaches $0.8531$, $0.8586$, and $0.8669$ on PushT, and $0.6081$ and $0.6204$ on TwoRoom. Measuring gap closure by $(\rho_{\mathrm{insrc}}-\rho_{\mathrm{sup}})/(\rho_{\mathrm{oracle}}-\rho_{\mathrm{sup}})$, using the same-batch two-mode mean for $\rho_{\mathrm{insrc}}$ to avoid cross-batch averaging, internal source construction closes $54.3\%$ ($1\%$), $58.0\%$ ($2\%$), and $41.0\%$ ($5\%$) of the gap from pure supervision ($\lambda=0.05$) to the pool oracle on PushT; at $5\%$, the single-teacher variant ($0.8532$) is within $0.014$ of the pool oracle ($0.8669$). On TwoRoom $1\%$ it closes about $34\%$ of that gap, and the remaining gap is bounded mainly by teacher pool fidelity at $1\%$ labels ($0.375$), pointing to teacher fidelity rather than downstream filtering as the lever for further improvement.

\subsection{Ablations on student capacity and pure pseudo-label distillation (testing the second half of P1 and P3)}
\label{sec:capacity}

\begin{table}[t]
\centering
\caption{Ablation over student capacity and pure pseudo-label distillation (mean $\pm$ sample standard deviation of $\rho_{\mathrm{pair}}$ over 10 seeds in one batch). Bold marks the highest mean in each column; paired $t$-tests and comparison directions against the default linear student are reported in the text.}
\label{tab:ablation_capacity}
\resizebox{\textwidth}{!}{%
\small
\setlength{\tabcolsep}{3.2pt}
\begin{tabular}{lccccc}
\toprule
Student configuration & \multicolumn{3}{c}{PushT label budget} & \multicolumn{2}{c}{TwoRoom label budget} \\
\cmidrule(lr){2-4}\cmidrule(lr){5-6}
 & 1\% & 2\% & 5\% & 1\% & 5\% \\
\midrule
Pure supervision ($\lambda_{\mathrm{reg}}=0.05$) & 0.7575\,$\pm$\,0.038 & 0.7946\,$\pm$\,0.024 & 0.8259\,$\pm$\,0.021 & 0.2772\,$\pm$\,0.122 & 0.5953\,$\pm$\,0.010 \\
Pure pseudo-label distillation ($w_{\mathrm{sup}}=0$) & 0.7914\,$\pm$\,0.022 & 0.8103\,$\pm$\,0.031 & 0.8247\,$\pm$\,0.015 & 0.3848\,$\pm$\,0.103 & 0.5837\,$\pm$\,0.013 \\
Linear residual student (default) & 0.8094\,$\pm$\,0.027 & 0.8317\,$\pm$\,0.033 & 0.8427\,$\pm$\,0.012 & \best{0.3899\,$\pm$\,0.103} & \best{0.5954\,$\pm$\,0.011} \\
MLP student (lr $5\times10^{-3}$) & \best{0.8164\,$\pm$\,0.039} & \best{0.8435\,$\pm$\,0.038} & 0.8494\,$\pm$\,0.024 & 0.3647\,$\pm$\,0.106 & 0.5674\,$\pm$\,0.010 \\
MLP student (lr $2\times10^{-2}$) & 0.8057\,$\pm$\,0.043 & 0.8399\,$\pm$\,0.044 & \best{0.8593\,$\pm$\,0.018} & 0.3630\,$\pm$\,0.104 & 0.5679\,$\pm$\,0.013 \\
\bottomrule
\end{tabular}
}%
\end{table}

Table~\ref{tab:ablation_capacity} and Figure~\ref{fig:mechanism}(b) test two direct predictions of the bias--variance relation in Eq.~\eqref{eq:bias_var}.

First consider \emph{pure pseudo-label distillation}, which drops labeled ground-truth anchoring ($w_{\mathrm{sup}}=0$) so the student sees only teacher pool pseudo-distances. It attains $0.7914$, $0.8103$, and $0.8247$ on PushT and $0.3848$ and $0.5837$ on TwoRoom. Relative to same-batch pure supervision, pure pseudo-label distillation wins decisively at the $1\%$ extreme low budget: $+0.0338$ on PushT $1\%$ (paired $t=4.89$, $p=8.6\times10^{-4}$) and $+0.1076$ on TwoRoom $1\%$ ($t=3.20$, $p=0.011$), and numerically on PushT $2\%$ ($+0.0157$, $t=2.24$, $p=0.051$). This verifies the second half of prediction P1: internal teacher pseudo-labels already carry geometric information sufficient to reconstruct physical latent geometry, so gains are not driven solely by the labeled anchor term. At the same time, on PushT adding labeled ground-truth anchoring ($w_{\mathrm{sup}}=1$) raises test correlation over same-batch pure pseudo-label distillation by $0.0181$, $0.0213$, and $0.0180$ (default linear student minus pure pseudo-label distillation: paired $t=3.30,\,3.14,\,3.06$; $p=0.009$, $0.012$, $0.014$), showing complementarity between ground-truth anchoring and dense pseudo-labels at low-to-mid budgets. On TwoRoom $5\%$, pure pseudo-label distillation falls below pure supervision by $0.0116$ ($t=-3.09$), confirming that at higher budgets with an imperfect teacher pseudo-labels cannot be used alone (the default linear student exceeds pure pseudo-label distillation by $0.0116$, paired $t=5.38$, $p=0.0004$).

Second consider \emph{linear versus MLP students}. We replace the student with a residual MLP initialized to be an exact identity map (hidden width $256$, GELU activation, zero-initialized last layer) and test two learning rates. On PushT, MLP students tie or slightly exceed the linear student (up to $0.8593$, a paired difference of $+0.0167$ over the same-batch linear baseline with $t=2.70$, $p=0.024$): when the teacher is sufficiently accurate, the approximation error of a linear metric for the physical distance field is already small, and extra capacity does not hurt. On TwoRoom the direction reverses: linear students reach $0.390$ and $0.595$ at $1\%$ and $5\%$, whereas MLP students at the two learning rates reach only $0.363$--$0.365$ and $0.567$--$0.568$; linear students win with paired $t=5.07$--$11.31$ (linear minus MLP, all $p<0.0007$). Pool fit to teacher pseudo-labels makes the mechanism concrete: on TwoRoom the linear student attains pool fit correlation of only $0.893$ ($1\%$) and $0.913$ ($5\%$) with the teacher, whereas MLP students reach $0.965$ and $0.937$. Fitting the teacher's pseudo-labels more closely leads to worse test physical distances, a direct signature of high-capacity students overfitting teacher pseudo-label error (variance term $V$ dominating). Together with the single- versus two-teacher findings in Section~\ref{sec:src_ablation}, these results complete the test of prediction P3.

\subsection{Boundary of non-target directions and probe metrics}
\label{subsec:r2_detail}
Although internal relation source construction excels at composite physical distance ordering ($\rho_{\mathrm{pair}}$), mean $R^2$ in Table~\ref{tab:geom_aux} averages only a subset of variables and can hide per-variable behavior. We separately examine mean test linear probe $R^2$ for individual physical variables under internal source construction (the $\lambda_{\mathrm{reg}}=0.05$ batch): on PushT, the first three task coordinates attain $R^2$ of $0.770$, $0.646$, and $0.787$ at $1\%$ labels ($0.739$, $0.654$, and $0.797$ at $5\%$), preserving high coordinate-wise linear decodability. However, physical components 4 through 7, which are not included in the definition of $D_{ij}$ (component 4 measured in radians of angle), show clearly negative linear probe $R^2$ (approximately $-4.01$, $-0.34$, $-5.72$, and $-3.98$ at $1\%$ labels). On TwoRoom, agent $x$ and $y$ probe $R^2$ are extremely high ($0.995$ and $0.9995$), whereas target $x$ and $y$ probe $R^2$ average around $-0.03$ and $-0.07$; the four-variable mean $R^2$ on TwoRoom (about $0.47$) therefore mainly reflects linearly readable agent positions while target positions remain hard to decode linearly.

This negative observation defines the exact scope of our geometric claim: Euclidean distance in the $192$-dimensional student space also carries energy along many non-task directions. Internal source construction and linear distillation calibrate \emph{global pairwise relative ordering under the chosen physical ground-truth distance definition} (raising $\rho_{\mathrm{pair}}$ from $0.188$ to $0.391/0.598$ already substantially improves composite distance ordering); they do not make every physical coordinate an ideal linear orthogonal basis direction, nor do they guarantee alignment of non-supervised variable distances. This also explains why effective rank, coordinate probe $R^2$, and pairwise Spearman correlation can move in different directions: they measure different facets of geometry.

\subsection{Cross-backbone generalization across pretrained seeds}
\label{sec:cross_backbone}
The main experiments above used features from LeWM four-task seed $3073$. To test whether internal source construction depends on that specific encoder seed, we repeat the full comparison on two additional independent pretrained seeds of the LeWM four-task model, $3072$ and $3074$ (uncalibrated PushT $\rho_{\mathrm{pair}}$ of $0.6643$ and $0.6386$, both below $3073$'s $0.7416$; uncalibrated TwoRoom values $0.1897$ and $0.2089$). The cross-backbone batch uses the exact same training code path, label masks, pool sampling seeds, and hyperparameters ($\lambda_{\mathrm{reg}}=0.05$, etc.) with training seeds $11$--$20$. To keep external sources disjoint from each target backbone, external-source mean and external-source consensus filtering baselines on each target always use \emph{the other two seeds} (for target $3072$, sources $3073$ and $3074$; for target $3074$, sources $3072$ and $3073$; for target $3073$, sources $3072$ and $3074$ as in the main table). On target backbone $3073$, our method and all baseline conditions (including $\lambda_{\mathrm{reg}}=5.0$ pure supervision) are drawn directly from the same main experimental batch, with means, sample standard deviations, and per-seed values identical to Table~\ref{tab:main_sp}, and all paired statistics computed within the same batch.

\begin{table}[t]
\centering
\caption{Test distance correlation $\rho_{\mathrm{pair}}$ on three LeWM pretraining backbone seeds ($3072$, $3073$, $3074$; mean $\pm$ sample standard deviation over 10 paired seeds $11$--$20$ sharing label masks within each backbone). External-source baselines for each target backbone use the other two pretraining seeds so that model weights never overlap. Bold marks the highest mean among trained methods for each backbone and budget (zero-training uncalibrated backbone excluded). For backbone $3073$ every row is identical to Table~\ref{tab:main_sp}.}
\label{tab:cross_backbone}
\resizebox{\textwidth}{!}{%
\small
\setlength{\tabcolsep}{4pt}
\begin{tabular}{llccccc}
\toprule
Backbone & Method & \multicolumn{3}{c}{PushT $\rho_{\mathrm{pair}}$} & \multicolumn{2}{c}{TwoRoom $\rho_{\mathrm{pair}}$} \\
\cmidrule(lr){3-5}\cmidrule(lr){6-7}
 &  & 1\% & 2\% & 5\% & 1\% & 5\% \\
\midrule
3072 & Uncalibrated backbone & 0.6643 & 0.6643 & 0.6643 & 0.1897 & 0.1897 \\
 & Pure supervision ($\lambda_{\mathrm{reg}}=0.05$) & 0.7175\,$\pm$\,0.021 & 0.7349\,$\pm$\,0.020 & 0.7473\,$\pm$\,0.009 & 0.2431\,$\pm$\,0.106 & 0.5852\,$\pm$\,0.012 \\
 & Pure supervision ($\lambda_{\mathrm{reg}}=5.0$) & 0.7161\,$\pm$\,0.020 & 0.7254\,$\pm$\,0.016 & 0.7384\,$\pm$\,0.007 & \best{0.3937\,$\pm$\,0.066} & 0.5446\,$\pm$\,0.019 \\
 & External source mean & 0.6046\,$\pm$\,0.040 & 0.6341\,$\pm$\,0.039 & 0.6608\,$\pm$\,0.040 & 0.3369\,$\pm$\,0.023 & 0.4758\,$\pm$\,0.010 \\
 & External source consensus & 0.6126\,$\pm$\,0.033 & 0.6414\,$\pm$\,0.036 & 0.6633\,$\pm$\,0.042 & 0.3532\,$\pm$\,0.026 & 0.4975\,$\pm$\,0.012 \\
 & Internal relation source (ours) & \best{0.7191\,$\pm$\,0.031} & \best{0.7397\,$\pm$\,0.027} & \best{0.7573\,$\pm$\,0.009} & 0.3683\,$\pm$\,0.086 & \best{0.5891\,$\pm$\,0.013} \\
\midrule
3073 & Uncalibrated backbone & 0.7416 & 0.7416 & 0.7416 & 0.1883 & 0.1883 \\
 & Pure supervision ($\lambda_{\mathrm{reg}}=0.05$) & 0.7575\,$\pm$\,0.038 & 0.7946\,$\pm$\,0.024 & 0.8259\,$\pm$\,0.021 & 0.2772\,$\pm$\,0.122 & 0.5953\,$\pm$\,0.010 \\
 & Pure supervision ($\lambda_{\mathrm{reg}}=5.0$) & 0.7947\,$\pm$\,0.026 & 0.8057\,$\pm$\,0.023 & 0.8225\,$\pm$\,0.014 & \best{0.3992\,$\pm$\,0.062} & 0.5508\,$\pm$\,0.016 \\
 & External source mean & 0.7256\,$\pm$\,0.041 & 0.7460\,$\pm$\,0.041 & 0.7859\,$\pm$\,0.022 & 0.3509\,$\pm$\,0.029 & 0.4880\,$\pm$\,0.013 \\
 & External source consensus & 0.7295\,$\pm$\,0.033 & 0.7500\,$\pm$\,0.037 & 0.7997\,$\pm$\,0.022 & 0.3658\,$\pm$\,0.029 & 0.5166\,$\pm$\,0.012 \\
 & Internal relation source (ours) & \best{0.8098\,$\pm$\,0.031} & \best{0.8292\,$\pm$\,0.031} & \best{0.8408\,$\pm$\,0.008} & 0.3907\,$\pm$\,0.102 & \best{0.5975\,$\pm$\,0.012} \\
\midrule
3074 & Uncalibrated backbone & 0.6386 & 0.6386 & 0.6386 & 0.2089 & 0.2089 \\
 & Pure supervision ($\lambda_{\mathrm{reg}}=0.05$) & 0.7708\,$\pm$\,0.060 & 0.7891\,$\pm$\,0.042 & \best{0.8119\,$\pm$\,0.031} & 0.3186\,$\pm$\,0.116 & \best{0.6023\,$\pm$\,0.011} \\
 & Pure supervision ($\lambda_{\mathrm{reg}}=5.0$) & 0.7572\,$\pm$\,0.033 & 0.7770\,$\pm$\,0.025 & 0.7928\,$\pm$\,0.013 & \best{0.4039\,$\pm$\,0.070} & 0.5606\,$\pm$\,0.017 \\
 & External source mean & 0.6608\,$\pm$\,0.036 & 0.6858\,$\pm$\,0.031 & 0.6927\,$\pm$\,0.033 & 0.3302\,$\pm$\,0.028 & 0.4840\,$\pm$\,0.015 \\
 & External source consensus & 0.6544\,$\pm$\,0.040 & 0.6939\,$\pm$\,0.035 & 0.7141\,$\pm$\,0.035 & 0.3514\,$\pm$\,0.031 & 0.5121\,$\pm$\,0.012 \\
 & Internal relation source (ours) & \best{0.7849\,$\pm$\,0.037} & \best{0.8024\,$\pm$\,0.037} & 0.8096\,$\pm$\,0.024 & 0.3882\,$\pm$\,0.079 & 0.5993\,$\pm$\,0.011 \\
\bottomrule
\end{tabular}
}%
\end{table}

Table~\ref{tab:cross_backbone} supports three conclusions. First, \textbf{advantages over external-source templates reproduce robustly across backbones}. Internal source construction achieves a higher mean than external-source mean distillation in all $15$ combinations (paired differences $+0.0314$ to $+0.1241$), reaching per-seed paired significance ($p<0.05$) in $13$ and positive but non-significant means in the remaining $2$ (TwoRoom $1\%$ on backbones $3072$ and $3073$), with no negative-difference combination. It wins on $10/10$ seeds in all $9$ PushT combinations and all $3$ TwoRoom $5\%$ combinations. Against external-source consensus filtering, our method likewise leads in mean in all $15$ combinations (differences $+0.0151$ to $+0.1305$), with significance on all $9$ PushT and all $3$ TwoRoom $5\%$ combinations ($12/15$) and positive non-significant means on all three TwoRoom $1\%$ combinations. External-source mean distillation on backbones $3072$ and $3074$ depresses PushT correlation to $0.60$--$0.71$ (below the uncalibrated backbones at $0.664$ and $0.639$), confirming that cross-encoder template misalignment is not an artifact specific to seed $3073$.

Second, \textbf{the mechanism signature of ``high teacher pool fidelity and linear students surpassing teacher direct test'' repeats on every backbone.} On PushT, internal teacher pool Spearman stays high at $0.9518$--$0.9935$ across the three backbones, while direct test correlation of the same teachers is only $0.3875$--$0.4157$; after linear residual metric distillation, student PushT test correlation rises to $0.7191$--$0.8408$, an absolute gain of $+0.055$ to $+0.171$ over uncalibrated backbones. On TwoRoom, teacher pool correlation is $0.3589$--$0.6246$ and direct teacher test correlation is only $0.0609$--$0.1036$, yet students reach $0.3683$--$0.5993$ (an absolute gain of $+0.179$ to $+0.409$ over uncalibrated backbones). Nonlinear relation teachers propagating high-fidelity distance fields on the pool and low-capacity linear metric students filtering out pairwise extrapolation residuals is therefore a structural phenomenon stable across pretraining seeds, not a quirk of one encoder.

Third, \textbf{the regime of advantage over pure supervision is clear but does not uniformly dominate well-regularized pure supervision on every backbone and budget.} Against pure supervision with our default regularization ($\lambda_{\mathrm{reg}}=0.05$), our method is significantly positive in $7$ of $15$ cells, non-significant in $8$, and significantly negative in $0$. TwoRoom $1\%$ leads significantly on all three backbones (paired differences $+0.1252$, $+0.1135$, and $+0.0696$; $p=0.0013$, $0.0067$, and $0.024$), supporting prediction P1 on breaking the anchor-subspace bottleneck at extremely low labels. TwoRoom $5\%$, however, ties pure supervision on all three backbones (pure supervision already saturates at $0.585$--$0.602$), and PushT $1\%$ gains are significant on $3073$ ($+0.0523$) but non-significant on $3072$ and $3074$ ($+0.0016$ and $+0.0140$), where pure supervision already reaches $0.7175$ and $0.7708$ from about $36$ anchors and has less headroom. Against strongly regularized pure supervision ($\lambda_{\mathrm{reg}}=5.0$), our method is significantly positive in $9$ of $15$ cells (PushT $2\%$ wins significantly on both $3073$ and $3074$, PushT $1\%$ on $3074$, PushT $5\%$ on all three backbones, and TwoRoom $5\%$ on all three backbones by $+0.039$--$+0.047$), non-significant in the remaining $6$, and significantly negative in $0$. The one notable boundary is TwoRoom $1\%$, where strongly regularized pure supervision has slightly higher means on all three backbones ($0.3937/0.3992/0.4039$ versus $0.3683/0.3907/0.3882$; differences $-0.025$, $-0.009$, and $-0.016$, all non-significant with $p=0.28$, $0.77$, $0.61$). Strong Frobenius shrinkage is itself a strong baseline for high-dimensional sparse-anchor problems, and our single untuned regularization setting ($\lambda_{\mathrm{reg}}=0.05$) is not specifically tuned for TwoRoom $1\%$. The cross-backbone evidence thus supports a precise claim: internal source construction robustly calibrates latent distance geometry across backbones and reliably removes external-source template misalignment; relative to pure supervision, its gains concentrate in extremely low label budgets and TwoRoom positional geometry alignment under default regularization, rather than universally replacing well-regularized direct supervision at all budgets.

\subsection{Downstream closed-loop planning success rates}
\label{subsec:planning_cem}
Offline geometric metrics measure how well latent Euclidean distance preserves pairwise physical distance ordering. To test whether this global geometric calibration transfers to end-to-end control, we use SADL's official evaluation script and protocol \cite{sun2026sadl} to run LeWM closed-loop planning, inserting three post-hoc distance costs directly as planner terminal costs while keeping the world model encoder, predictor, and all planning hyperparameters unchanged.

\paragraph{Planning protocol and three terminal costs}
Planning uses the official Pure CEM timed solver with $300$ candidate samples, $30$ optimization iterations, elite count $30$, variance scale factor $1.0$, planning horizon $5$, rollout step and action block both $5$, goal offset of $25$ frames, per-episode evaluation budget of $50$ steps, and actor warm-start disabled. Let $\hat{\boldsymbol h}$ be the predictor's latent feature at the end of the planning horizon, $\boldsymbol h_g$ the goal-frame latent feature, and $\mathrm{sd}_b$ the per-dimension standard deviation of backbone features on the unlabeled training pool (computed from backbone features alone without any labels). The three terminal costs are:
\begin{itemize}
    \item \textbf{Native Euclidean cost:} LeWM/SADL's default latent terminal cost $J_{\mathrm{native}}=\|\hat{\boldsymbol h}-\boldsymbol h_g\|_2^2$, uncalibrated.
    \item \textbf{Per-dimension standardization control:} with elementwise standardized residual $\boldsymbol u=(\hat{\boldsymbol h}-\boldsymbol h_g)/\mathrm{sd}_b$, the cost is $J_{\mathrm{diag}}=\|\boldsymbol u\|_2^2$. It rescales coordinate axes only by unlabeled pool variance, without any correlation structure, isolating the effect of axis-wise rescaling on candidate ranking.
    \item \textbf{Mahalanobis calibrated cost:} $J_{\mathrm{mah}}=\|\boldsymbol u(\boldsymbol I+\boldsymbol W)\|_2^2$ where $\boldsymbol W$ is the offline linear residual student matrix (isomorphic to squared Euclidean distance in the offline calibrated embedding $\boldsymbol Z=\boldsymbol X_{\mathrm{norm}}(\boldsymbol I+\boldsymbol W)$). We test two label budgets, $1\%$ and $5\%$. To avoid selecting a favorable student training random seed, the matrix $\boldsymbol W$ from fixed student training seed $11$ is used uniformly for all backbones and planning runs.
\end{itemize}

\paragraph{Start pool construction and strict pairing}
Closed-loop evaluation runs on the official SADL evaluation HDF5 data; because the raw PushT file is large (about $46\,\mathrm{GB}$), we losslessly extracted $400$ non-overlapping consecutive $26$-frame trajectory segments per task as start pools ($10{,}400$ frames per environment). At goal offset $25$, the starting position is fixed at frame $0$ of a segment and the goal frame at frame $25$. For each evaluation sampling seed, the official sampler draws $\mathrm{num\_eval}=100$ initial states without replacement, so \emph{the 100 starting episodes within one evaluation seed come from 100 disjoint independent trajectory segments}. We use evaluation sampling seeds $s\in\{0,1,42\}$, giving $3$ seeds $\times$ $100$ starting episodes. We verified episode by episode that within each task--backbone--evaluation-seed group, all four cost conditions sample identical trajectory identifiers and starting step sequences, forming exact episode-level pairs. Planning runs $2$ tasks $\times$ $3$ backbones $\times$ $4$ cost conditions (native and per-dimension standardization costs are label-independent and run once each) $\times$ $3$ evaluation seeds $=72$ formal evaluations and $7{,}200$ closed-loop episodes, all completed ($72/72$).

Statistics are reported under two protocols with independence details made explicit. First, we run two-sided exact binomial McNemar tests within each evaluation seed over its $100$ non-overlapping episodes (no cross-segment overlap within a test, though $n=100$ per seed limits power). Second, we treat the success-rate difference of each backbone--evaluation-seed pair ($9$ aggregate units) as the unit of observation in paired $t$-tests (episodes sampled from the same pool of $400$ segments overlap by roughly $22$--$33$ starting segments across evaluation seeds, so we do not rely solely on pooled 300-episode McNemar values to inflate significance). Native-cost success rates on this local starting-segment subset should not be equated directly with SADL paper/README numbers on the full official evaluation distribution, which depend on the start-segment distribution; all conclusions here rest on within-pool paired differences between conditions.

\begin{table}[t]
\centering
\caption{Closed-loop CEM planning success rates (\%) under the official LeWM SADL protocol (mean $\pm$ sample standard deviation across 3 evaluation sampling seeds $0,1,42$, 100 non-overlapping starting segments per seed; fixed student training seed $11$ and fixed official CEM hyperparameters). Bold marks the highest mean among the four costs in each row; statistical comparisons are paired per episode as described in the text.}
\label{tab:planning_cem}
\resizebox{\textwidth}{!}{%
\small
\setlength{\tabcolsep}{4pt}
\begin{tabular}{llcccc}
\toprule
Task & Backbone & Native Euclidean & Per-dim standardization & Mahalanobis ($1\%$ labels) & Mahalanobis ($5\%$ labels) \\
\midrule
PushT & 3073 & 68.67\,$\pm$\,5.51 & 68.67\,$\pm$\,5.51 & 67.33\,$\pm$\,5.69 & \best{69.67\,$\pm$\,6.43} \\
PushT & 3072 & \best{46.00\,$\pm$\,7.55} & 42.33\,$\pm$\,5.69 & 41.00\,$\pm$\,6.56 & 43.33\,$\pm$\,9.71 \\
PushT & 3074 & 69.67\,$\pm$\,4.93 & 71.00\,$\pm$\,1.00 & 70.33\,$\pm$\,3.21 & \best{72.67\,$\pm$\,3.79} \\
\midrule
TwoRoom & 3073 & 95.00\,$\pm$\,1.73 & 94.67\,$\pm$\,2.52 & 98.67\,$\pm$\,1.15 & \best{99.67\,$\pm$\,0.58} \\
TwoRoom & 3072 & 95.33\,$\pm$\,1.15 & 95.00\,$\pm$\,2.65 & 97.33\,$\pm$\,0.58 & \best{99.67\,$\pm$\,0.58} \\
TwoRoom & 3074 & 94.67\,$\pm$\,2.08 & 95.33\,$\pm$\,0.58 & 94.00\,$\pm$\,2.00 & \best{99.33\,$\pm$\,1.15} \\
\bottomrule
\end{tabular}
}%
\end{table}

Table~\ref{tab:planning_cem} shows clear \emph{task dependence} in how geometric gains transfer: on TwoRoom, whose initial geometry is severely distorted, calibrated Mahalanobis costs yield significant and cross-backbone consistent success-rate gains; on PushT, where contact dynamics and pose alignment matter, large gains in offline distance ordering do not automatically convert into higher planning success.

First, \textbf{TwoRoom at $5\%$ budget gains consistently and significantly across all three backbones, from relational structure rather than variance scaling.} Native cost success rates on backbones $3073$, $3072$, and $3074$ are $95.00\%$, $95.33\%$, and $94.67\%$ (already high), and the per-dimension standardization control gives $94.67\%$, $95.00\%$, and $95.33\%$---differences of only $-0.33$, $-0.33$, and $+0.67$ percentage points from native, all non-significant in 3-seed paired $t$-tests ($p>0.6$). Rescaling coordinates by pool variance alone has virtually no effect on TwoRoom planning. By contrast, Mahalanobis costs trained at $5\%$ label budget raise success on the three backbones to $99.67\%$ ($+4.67$ points), $99.67\%$ ($+4.33$ points), and $99.33\%$ ($+4.67$ points). Across all $9$ backbone--evaluation-seed aggregate units, differences relative to native cost are all positive ($+1$ to $+7$ percentage points, mean $+4.56$ points), with paired $t$-test $p=8.6\times10^{-5}$ and two-sided sign test $p=0.0039$. Differences relative to per-dimension standardization are also positive in $9/9$ units (mean $+4.56$ points, paired $t$-test $p=1.7\times10^{-4}$). Within individual evaluation seeds' $100$ non-overlapping episodes, $4$ of the $9$ McNemar exact tests individually reach $p<0.05$ ($p=0.0156$--$0.0313$), and the remaining $5$ also have positive differences with none negative. As supplementary consistency evidence, aggregating discordant pairs across the three evaluation seeds (which share a small fraction of starting segments across seeds and are not treated as an independent-sample inference) shows $41$ episodes turning losses into wins and $0$ turning wins into losses for Mahalanobis $5\%$ versus native out of $900$ paired episode runs. At $1\%$ label budget on TwoRoom, improvements are mostly positive but uneven: $+3.67$ points on backbone $3073$ ($+2$, $+4$, $+5$ across evaluation seeds), $+2.00$ on $3072$ (non-significant), and $-0.67$ on $3074$ (near-ceiling fluctuation), averaging $+1.67$ points across the $9$ units ($7/9$ positive, paired $t$-test $p=0.086$). This budget gradient aligns with offline geometry gains: TwoRoom's initial $\rho_{\mathrm{pair}}$ is only about $0.19$, and raising it to about $0.60$ at $5\%$ makes relative distance ordering of candidate rollouts accurate enough to push an already high native success rate close to saturation.

Second, \textbf{on PushT, significant offline $\rho_{\mathrm{pair}}$ gains do not translate into CEM success gains under fixed planning hyperparameters.} At $1\%$ budget, Mahalanobis cost differs from native by only $-1.33$ and $+0.67$ percentage points on backbones $3073$ and $3074$ (both non-significant). On backbone $3072$, which has the weakest initial geometry and lowest native planning rate, the three evaluation differences are $-5$, $-4$, and $-6$ points (mean $-5.00$ points, 3-seed paired $t$-test $p=0.013$; however, per-seed $100$-episode McNemar $p$-values are $0.30$, $0.42$, and $0.07$, none reaching $0.05$). Notably, per-dimension standardization alone already drops PushT success on $3072$ by $3.67$ points relative to native ($46.00\%\to42.33\%$), while the difference between Mahalanobis $1\%$ and per-dimension standardization is only $-1.33$ points and non-significant (pooled observational McNemar $p=0.65$, per-seed non-significant). Part of the drop on $3072$ therefore stems from changes in cost scale distribution perturbing fixed-temperature CEM rather than from the relational calibration direction itself. At $5\%$ budget, Mahalanobis differences on the three PushT backbones are $+1.00$ ($3073$), $-2.67$ ($3072$), and $+3.00$ ($3074$) points, averaging $+0.44$ points over the $9$ units (paired $t$-test $p=0.72$), all non-significant. Neither PushT Mahalanobis $1\%$ nor $5\%$ shows a statistically significant planning advantage over native or per-dimension standardization costs.

Third, \textbf{why better geometry does not always yield better planning: coupling between ground-truth distance definition and planner geometry.} The mixed ``TwoRoom effective, PushT near-neutral'' pattern does not weaken the geometric claim; it pinpoints two coupling conditions between global pairwise distance geometry and closed-loop decisions. First, \emph{whether the calibrated ground-truth distance $D_{ij}$ covers the physical variables required by the task success criterion}: PushT's $D_{ij}$ here contains only three position components and explicitly excludes the T-block orientation angle (Section~\ref{subsec:r2_detail} found strongly negative linear probe $R^2$ on such unsupervised angle dimensions after calibration). PushT task success requires both block position and orientation at the goal, so aligning positional distance geometry can raise $\rho_{\mathrm{pair}}$ from about $0.74$ to $0.84$ without correcting orientation-relevant cost directions. TwoRoom goal navigation is essentially two-dimensional position reachability, whose decisive relations are fully captured by the distance definition, allowing global geometry improvements to transfer directly to planning. Second, \emph{whether the scale and covariance structure of the terminal cost match the fixed planner exploration distribution}: CEM updates its sampling distribution from differences in candidate returns. To keep the post-hoc replacement bias-free and tuning-free, we froze all exploration hyperparameters at official defaults (notably variance scale $1.0$, sample count, and iteration count) without retuning temperature for Mahalanobis distances. Contact-rich pushing dynamics in PushT are more sensitive to local cost-gradient direction and candidate sharpness, and even diagonal scaling alone caused a $3.67$-point swing on backbone $3072$. We therefore bound the planning conclusion precisely: global latent distance geometry improvements from internal relation source construction are real, cross-backbone robust geometric properties that directly produce reproducible closed-loop gains on tasks dominated by aligned positional relations (TwoRoom); on tasks with unsupervised key physical degrees of freedom and contact nonlinearity (PushT), converting geometric gains into closed-loop planning gains further requires extending the supervised distance definition to the full task state and co-calibrating planner cost scale.

\section{Why Consensus Filtering and Feedback Have Limited Effect in Continuous Geometry}
\label{sec:dipat_boundary}
DiPat's consensus admission and feedback loop improve pseudo-label quality in discrete node classification \cite{liu2026dipat}, but their role in continuous latent distance geometry is not obvious. This section compares these operations on external versus internal sources and tests whether stacking them on internal relation source construction yields additional gains.

\subsection{Positive effects of consensus filtering on external sources and the template ceiling}
External consensus filtering is not inherently ineffective. In our earlier external-source main batch, relative to external-source mean sharing identical target values, external consensus filtering improves PushT $5\%$ from $0.7859$ to $0.7997$ (paired difference $+0.0139$, $t=6.91$, $p=7.0\times10^{-5}$, and significantly above equal-size random-subset filtering at $0.7864$); on TwoRoom $1\%$ it improves $0.3509$ to $0.3658$ ($t=5.36$, while reducing cross-seed standard deviation to $0.029$), and on TwoRoom $5\%$ from $0.4880$ to $0.5166$ ($t=15.94$). In earlier cross-source-pair and cross-architecture robustness tests it also stably beat source averaging on all eight cross-architecture combinations on TwoRoom. When an external source pair's consensus template is already of reasonable quality and inter-source disagreement genuinely corresponds to larger error, consensus admission reduces noisy distillation.

What prevents external-source filtering from replacing internal source construction is its \emph{ceiling of template quality}. External encoders were never trained on target physical distances: the correlation between their full-pool mean pseudo-distances and physical ground-truth distances on PushT test pairs is only about $0.68$. Even on the quartile-consensus subset, pseudo-label correlation rises only from $0.683$ to about $0.720$ (versus $0.537$ on the non-consensus subset). Linear metric projection (Section~\ref{subsec:projection}) faithfully retains global metric biases in the source template: discarding $15\%$--$40\%$ of high-disagreement pairs cannot turn an inherently biased metric template into a $0.97$-fidelity physical distance field. External filtering therefore tops out at $0.7997$ on PushT $5\%$, clearly below internal source construction ($0.8408$, and $0.8532$ for the single-teacher variant). Internal source construction bypasses this ceiling by first training high-fidelity relation teachers on physical ground truth and securing correct metric directions of pool pseudo-distances from the outset.

\subsection{Controlled ablation of stacking filtering and feedback on internal sources}
The internal source likewise contains two separately trained mode branches (each reading orthogonal half-space features), so both DiPat operations---the quartile consensus valve, and $5$-round bootstrap feedback that recomputes consensus masks and lets each mode regress its own pseudo-labels on the consensus set without overwriting labeled ground truth---can be transplanted directly for controlled testing.

\begin{table}[t]
\centering
\caption{Ablation of consensus filtering and pseudo-label feedback on top of internal source construction (mean $\pm$ sample standard deviation of $\rho_{\mathrm{pair}}$ over 10 seeds in one batch). Bold marks the highest mean in each column only; paired $t$-statistics and $p$-values relative to full-pool distillation are given in the text.}
\label{tab:ablation_dipat_ops}
\resizebox{\textwidth}{!}{%
\small
\setlength{\tabcolsep}{3.2pt}
\begin{tabular}{lccccc}
\toprule
Student relation targets & \multicolumn{3}{c}{PushT label budget} & \multicolumn{2}{c}{TwoRoom label budget} \\
\cmidrule(lr){2-4}\cmidrule(lr){5-6}
 & 1\% & 2\% & 5\% & 1\% & 5\% \\
\midrule
Full-pool distillation (default) & 0.8098\,$\pm$\,0.031 & 0.8292\,$\pm$\,0.031 & 0.8408\,$\pm$\,0.008 & 0.3907\,$\pm$\,0.102 & 0.5975\,$\pm$\,0.012 \\
Initial quartile-consensus subset & 0.8028\,$\pm$\,0.033 & 0.8238\,$\pm$\,0.031 & 0.8463\,$\pm$\,0.011 & \best{0.3969\,$\pm$\,0.093} & \best{0.5982\,$\pm$\,0.011} \\
Size-matched random subset & 0.8081\,$\pm$\,0.032 & 0.8249\,$\pm$\,0.031 & 0.8436\,$\pm$\,0.023 & 0.3958\,$\pm$\,0.099 & 0.5975\,$\pm$\,0.012 \\
5-round consensus + feedback & 0.8021\,$\pm$\,0.034 & 0.8217\,$\pm$\,0.028 & 0.8408\,$\pm$\,0.015 & 0.3871\,$\pm$\,0.103 & 0.5955\,$\pm$\,0.011 \\
5-round size-matched random control & \best{0.8106\,$\pm$\,0.035} & \best{0.8297\,$\pm$\,0.030} & \best{0.8548\,$\pm$\,0.010} & 0.3860\,$\pm$\,0.103 & 0.5941\,$\pm$\,0.012 \\
\bottomrule
\end{tabular}
}%
\end{table}

Table~\ref{tab:ablation_dipat_ops} reports within-batch comparisons. The gap between default full-pool distillation and ``initial quartile-consensus subset filtering (without feedback)'' is small overall. Paired differences of static filtering minus full pool at the five PushT and TwoRoom budgets are $-0.0070$, $-0.0054$, $+0.0055$, $+0.0062$, and $+0.0006$, with two-sided paired $p$-values $0.182$, $0.136$, $0.213$, $0.091$, and $0.484$ (all non-significant). Differences of size-matched random subsets from full pool are likewise non-significant ($p=0.44$, $0.15$, $0.73$, $0.059$, $0.99$), and paired differences of random subset minus static filtering are non-significant too ($p=0.26$, $0.79$, $0.69$, $0.69$, $0.53$), so small positive or negative fluctuations cannot be attributed to consensus filtering itself. Adding $5$-round feedback (training source modes on their own predictions on consensus pairs as pseudo-labels while keeping the student's $200$-epoch training uninterrupted) yields means no higher than full-pool default on all five budgets (differences $-0.0077$ to $-0.0001$). The highest mean in the PushT $5\%$ column appears on the ``5-round size-matched random subset'' control ($0.8548$ versus $0.8408$ full pool; paired difference $+0.0140$, $t=3.93$, $p=0.0035$). However, this single-cell positive shift does not reproduce on PushT $1\%/2\%$ (differences $+0.0007/+0.0005$, $p=0.68/0.77$), in the initial size-matched random subset ($0.8436$, $p=0.73$), or on TwoRoom (where at $5\%$ it is instead significantly \emph{below} full pool, $t=-2.64$, $p=0.027$). Lacking cross-budget and cross-task consistency, we do not interpret it as a stable benefit of feedback or filtering.

To separate ``the source is changing'' from ``the student suffers from non-stationary targets across rounds'', we ran a further control that reuses the saved per-round source pseudo-label snapshots and consensus masks from the $5$-round loop, but \emph{retrains the student independently from $W=0$ at every round} (eliminating cross-round gradient accumulation). Student test distance correlation trajectories across the five rounds are nearly flat (Figure~\ref{fig:mechanism}(c)): $[0.7708,\,0.7716,\,0.7722,\,0.7713,\,0.7716]$ on PushT $1\%$, $[0.8070,\,0.8078,\,0.8079,\,0.8085,\,0.8080]$ on PushT $5\%$, $[0.4097,\,0.4107,\,0.4095,\,0.4084,\,0.4073]$ on TwoRoom $1\%$, and $[0.5926,\,0.5930,\,0.5910,\,0.5908,\,0.5923]$ on TwoRoom $5\%$. Meanwhile, offline test accuracy of the source networks themselves changes negligibly after feedback rounds. Iteration neither improves the student nor supplies new information to the source.

\subsection{Three-level mechanistic checks: why filtering and feedback fail in continuous geometry}
A single null improvement is not enough to locate a mechanism boundary: stacking might fail because source disagreement cannot signal error, because filtering shifts the pair distance distribution, or because of continuous regression loss geometry itself. We test these three levels in order.

\begin{table}[t]
\centering
\caption{Offline consistency diagnostics of the internal two-mode teacher on the unlabeled candidate pool (offline diagnostic batch). Consensus share is the fraction of pairs falling in the same standardized quartile bin under both modes; the next three columns report Spearman correlations $\rho_{\mathrm{sp}}$ between mean pseudo-labels and pool ground-truth distances on the full, consensus, and non-consensus subsets; the disagreement--error correlation $r$ is the Pearson correlation between $|r_1-r_2|$ and absolute pseudo-label error; the last two columns are mean physical ground-truth distances $\bar{D}$ of consensus and non-consensus pairs.}
\label{tab:app_cons_diag}
\resizebox{\textwidth}{!}{%
\small
\setlength{\tabcolsep}{3pt}
\begin{tabular}{lcccccccc}
\toprule
Task & Budget & Cons. share & Pool $\rho_{\mathrm{sp}}$ & Cons. $\rho_{\mathrm{sp}}$ & Non-cons. $\rho_{\mathrm{sp}}$ & Dis.--err. $r$ & Cons. $\bar D$ & Non-cons. $\bar D$ \\
\midrule
PushT & 1\% & 86.3\% & 0.9658 & 0.9757 & 0.8170 & 0.464 & 2.142 & 1.975 \\
 & 2\% & 91.0\% & 0.9859 & 0.9899 & 0.8676 & 0.507 & 2.134 & 1.991 \\
 & 5\% & 93.6\% & 0.9946 & 0.9955 & 0.9061 & 0.507 & 2.128 & 1.996 \\
\midrule
TwoRoom & 1\% & 57.9\% & 0.3625 & 0.4296 & 0.2327 & 0.160 & 2.698 & 2.616 \\
 & 5\% & 71.9\% & 0.6088 & 0.6659 & 0.3973 & 0.098 & 2.710 & 2.535 \\
\bottomrule
\end{tabular}
}%
\end{table}

\paragraph{Hypothesis 1: disagreement between internal modes does not indicate pseudo-label error.}
Direct offline measurements (Table~\ref{tab:app_cons_diag}) reject this hypothesis. The residual correlation between the two internal modes on PushT is only $0.70$--$0.75$ (whereas external-source residuals correlate at $0.91$--$0.94$), so internal mode disagreement is more independent; moreover, Pearson correlation between inter-mode distance disagreement and absolute mean pseudo-label error reaches $0.46$--$0.51$ on PushT (versus only $0.03$--$0.09$ for external sources), so disagreement \emph{does} indicate error. After an offline split, pseudo-label quality on PushT consensus subsets is indeed much higher than on non-consensus subsets: at $5\%$ budget, consensus-subset Spearman is $0.9955$ versus $0.9061$ on non-consensus pairs; at $1\%$, $0.9757$ versus $0.8170$. The consensus valve does select higher-quality pseudo-label subsets offline, yet distilled students do not benefit. Hypothesis 1 is ruled out, shifting the question to whether filtering alters the pair distance distribution.

\paragraph{Hypothesis 2: selection bias in the distance distribution.}
Two independent regressors tend to agree on scale more consistently for long-displacement pairs, so the mean ground-truth distance of consensus pairs is indeed slightly higher than for non-consensus pairs ($2.142$ versus $1.975$ on PushT $1\%$). To test whether removing this shift in pair-length distribution makes filtering helpful, we ran a stratified control: pool pairs are divided into $20$ equal-frequency quantile bins of ground-truth distance, and \emph{within each distance bin} we compare equal-count subsets of ``consensus pairs selected by smallest $|r_1-r_2|$'' versus ``uniformly random pairs''. This holds the retained count and distance distribution fixed in every bin. On clean internal sources, stratified consensus minus stratified random differences are PushT $-0.0081$ ($t=-2.67$), $-0.0021$ ($t=-0.61$), and $-0.0089$ ($t=-2.44$), and TwoRoom $-0.0026$ ($t=-0.71$) and $+0.0018$ ($t=2.10$, only marginally positive). With distance distribution matched, consensus selection is no better than random sampling: Hypothesis 2 is also ruled out.

\paragraph{The mathematical explanation of the closed loop: gradient cancellation under squared loss and fixed-point contraction of self-labeling.}
With data-selection explanations ruled out, the answer lies in the difference between continuous regression and discrete classification loss geometry, directly confirmed by a third noise-injection experiment.

\emph{(1) Why does removing pairs with larger offline error fail to help the student?} Consider the squared relation loss on a pool pair $(i,j)$. Writing pseudo-labels as $\hat{u}_{ij} \approx D_{ij} + \eta_{ij}$ and stating the core expected structure in unstandardized squared distance for clarity (per-batch $z$-score standardization is only a batchwise affine rescaling and does not change the conclusion about error means), the loss is
\begin{equation}
\ell(\boldsymbol{W}) = \mathbb{E}_{(i,j)\sim \mathcal{P}}\Big[\big(f_{\boldsymbol{W}}(i,j) - D_{ij} - \eta_{ij}\big)^2\Big].
\end{equation}
Its expected gradient with respect to model output $f_{\boldsymbol{W}}$ satisfies
\begin{equation}
\nabla_{\boldsymbol{W}} \mathbb{E}[\ell(\boldsymbol{W})] = 2\,\mathbb{E}\big[(f_{\boldsymbol{W}} - D)\,\nabla_{\boldsymbol{W}} f_{\boldsymbol{W}}\big] \;-\; \underbrace{2\,\mathbb{E}\big[\eta_{ij}\,\nabla_{\boldsymbol{W}} f_{\boldsymbol{W}}(i,j)\big]}_{\text{extra drift term from pseudo-label error}} .
\label{eq:grad_noise}
\end{equation}
The first term is the target gradient pointing toward true physical distances $D$. Whether pseudo-label noise shifts the minimizer depends entirely on whether the \emph{extra drift term} $\mathbb{E}[\eta_{ij}\nabla_{\boldsymbol{W}} f_{\boldsymbol{W}}]$ is systematically nonzero and aligned against the true gradient. In discrete classification cross-entropy, a mislabeled sample (true class $B$, pseudo-label $A$) produces a \emph{directional, one-way} gradient: it consistently pushes class logits toward $A$ and away from $B$, rather than canceling positive against negative, so even a small fraction of wrong labels systematically drags the decision boundary. In continuous Euclidean regression, distance pseudo-label errors on pairs are positive and negative: one pair overestimated by $0.3$ and another underestimated by $0.3$ have gradients (weighted by current residuals) that largely cancel in pool averages. If errors are approximately zero-mean, or correlate only weakly with $|r_1-r_2|$ so that $\mathbb{E}[\eta_{ij}\nabla_{\boldsymbol{W}} f_{\boldsymbol{W}}]$ is close to $0$, filtering out pairs with large $|r_1-r_2|$ reduces the loss variance constant $\mathbb{E}[\eta^2]$ while barely moving the expected-loss minimizer $\boldsymbol{W}^*$. Averaging over $3.28\times10^4$ pool pairs (gradient noise variance scaling as $1/|\mathcal{P}|$) together with persistent anchoring by $2{,}048$ clean labeled pairs per round in $\ell_{\mathrm{sup}}$ makes the student's final position naturally insensitive to consensus-subset selection.

To test this cancellation directly, we injected strong artificial noise into both internal teachers' pool predictions independently, with Gaussian standard deviation equal to $50\%$ of target distance standard deviation (far exceeding natural pseudo-label residuals), and compared full-pool student training with students distilled from clean teachers. Degradation on the student side is minimal:
\begin{itemize}
    \item Noisy full-pool students reach $0.8091$, $0.8264$, and $0.8499$ on PushT $1\%$, $2\%$, and $5\%$, versus clean full-pool teacher baselines of $0.8098$, $0.8292$, and $0.8408$ (largest gap only $0.009$, with mixed signs);
    \item Noisy full-pool students on TwoRoom $1\%$ and $5\%$ reach $0.3888$ and $0.5940$, versus clean baselines of $0.3907$ and $0.5975$;
    \item Even under this strong noise injection, paired differences of consensus filtering on noisy sources versus noisy full-pool distillation are mostly non-significant or directionally unstable (PushT differences $-0.0063$ ($t=-1.89$), $+0.0026$ ($t=0.64$), and $-0.0038$ ($t=-1.26$); TwoRoom only small fluctuations of $+0.0026$ and $+0.0035$).
\end{itemize}
If $50\%$ extra independent noise barely degrades full-pool MSE distillation, the internal source's tiny, largely canceling natural residuals cannot yield sizable expected gains from ``filtering out the most discordant one-tenth or so'' either. What remains is mainly a change in pair count and random sampling variation, which is why consensus filtering and size-matched random subsets behave almost identically in Table~\ref{tab:ablation_dipat_ops}.

\emph{(2) Why is multi-round feedback a contraction to a fixed point rather than discrete bootstrapping?} In DiPat's discrete label space, each round emits hard labels $\hat y = \arg\max$. Changes in label entropy and shifts of inter-mode consensus boundaries can alter training targets in discrete jumps: once majority predictions for a sample flip class, its next-round supervision label becomes a new discrete class, giving the model an opportunity to escape initial mode-specific mistakes. In continuous distance regression feedback, the pseudo-label fed back to the source at each round is simply a real-valued forward prediction of the source network itself (or an average of two similar copies) with gradients detached. Let the current source function be $g^{(t)}$ and the feedback target $\hat u^{(t)} = \frac{1}{2}(g_0^{(t)}+g_1^{(t)})$. Updating parameters under squared loss to minimize $\mathbb{E}\|g^{(t+1)} - \hat u^{(t)}\|^2$ performs, in optimization terms, the projection
\begin{equation}
g^{(t+1)} \approx \Pi_{\mathcal{F}}\big(\hat u^{(t)}\big),
\end{equation}
where $\mathcal{F}$ is the function space reachable by the current neural parameterization. Because $g^{(t)}$ already lies in $\mathcal{F}$ (or near its current parameter neighborhood) and $\hat u^{(t)}$ is a combination of $g^{(t)}$'s own predictions, \emph{no external source of new information enters the target}; iteration merely averages and projects onto itself within the parameter submanifold $\mathcal{F}$. Under weak regularization and stochastic-gradient approximation, $g^{(t+1)} \approx g^{(t)}$, so $g$ itself is already near a fixed point of the map $\mathcal{T}(g) = \Pi_{\mathcal{F}}(\hat u(g))$ and the loop contracts toward it. This matches the observed cross-round variance below $0.002$ in the $5$-round re-initialized student trajectories of Figure~\ref{fig:mechanism}(c). The one substantive smoothing factor is averaging multiple mode predictions to reduce single-mode variance, which our default one-shot ``two-mode mean full-pool distillation'' (Eq.~\eqref{eq:pool_target}) already performs once at the source-construction stage.

To summarize this boundary: positive gains on external sources show that DiPat's consensus valve retains its original mechanism in our setting, and the conditions where its marginal benefit vanishes are specific. When an internal relation teacher already achieves $0.96$--$0.99$ pool fidelity and students are trained with continuous squared-error relation loss, non-systematic error that consensus filtering could additionally remove is already handled by full-pool averaging and linear metric projection, while continuous self-labeling feedback introduces no new physical label information. Omitting consensus filtering and feedback under these conditions therefore simplifies the pipeline without sacrificing accuracy and avoids non-stationary pseudo-label targets across rounds.

\section{Limitations and Scope}
\label{sec:limits}
Our conclusions should be understood within the following boundaries rather than extrapolated directly into universal laws:

First, the evaluated domains and object classes are limited: all quantitative results come from LeWM pretrained features ($192$-dimensional) on two simulated physical control environments, PushT and TwoRoom, with ground-truth physical distances defined over selected standardized physical state components (three position coordinates on PushT, four on TwoRoom). Cross-backbone validation covers three LeWM pretraining seeds ($3072$, $3073$, $3074$), but not other JEPA architectures (such as I-JEPA, V-JEPA, or other LeWM configurations) or non-simulation domains. If a downstream task requires full isometric geometry including rotational pose, velocity, or all physical state dimensions, $D_{ij}$ defined on a subset of variables aligns only that specified metric definition; strongly negative probe $R^2$ on non-task components (Section~\ref{subsec:r2_detail}) shows that Euclidean distance in a high-dimensional latent space still mixes in unsupervised directions. Whether internal teachers can reach pool pseudo-distance fidelity above $0.96$ on natural-image semantic similarity or cross-domain video data must be re-examined.

Second, source fidelity remains the ceiling at extremely low labels on TwoRoom: at TwoRoom $1\%$ labels the internal teacher's pool distance correlation is only $0.375$, so the student's correlation ($0.391$) remains well below the pool ground-truth diagnostic oracle ($0.608$). Our theory already indicates that projection and distillation filter non-metric residuals but cannot repair systematic bias in the teacher's global metric component. Improving generalization of the internal teacher itself at extremely low labels---for instance via self-supervised pretraining initialization on more unlabeled frames, physical-state structural priors, or data-augmentation consistency---is the direct route to raising this ceiling.

Third, the frozen-backbone and linear-residual student design assumes that calibration mainly reweights the metric linearly inside the original feature space. To isolate the mechanism and preserve representations we use a frozen encoder plus $Z=X(I+W)$. If pretrained features entangle target physical variables strongly nonlinearly such that deep nonlinear rotations are needed, linear student capacity introduces approximation error. At the other extreme, full end-to-end fine-tuning on small label budgets damages existing structure (in pilot runs, 30 fine-tuning steps dropped test distance correlation from unnormalized $0.5882$ to $0.5145$--$0.5558$ and mean task probe $R^2$ to $0.001$--$0.215$). Low-drift nonlinear post-hoc calibration that keeps backbone structure intact remains an open problem.

Fourth, several structural choices emerged from post-hoc exploratory iteration: the external baseline pair ($3072$, $3074$) was purposefully selected after observing mode differentiation; the two-half-space rotation and two-mode mean structure of the internal teacher were also fixed as defaults after iterative exploration (and later tested for non-uniqueness against a parameter-matched single-relation teacher). Main results and the three-level pure-supervision regularization grid are now computed in one batch under shared label masks with per-seed pairing, and each ablation table pairs conditions within its own batch (means of the same default condition across ablation batches differ by at most $0.002$). The overall method-development trajectory remains observation-driven mechanistic exploration rather than preregistered independent confirmation; we report negative results, simplified-structure controls, and parameter grids in the main text or appendix, provide independent replication across three pretrained backbone seeds in Section~\ref{sec:cross_backbone}, and leave cross-architecture and further environment validation to future work.

Fifth, closed-loop planning gains depend on task structure and cost definition: Section~\ref{subsec:planning_cem} verified this under the official SADL CEM protocol across three backbones. TwoRoom at $5\%$ budget improves consistently and significantly (from about $95\%$ to $99.3\%$--$99.7\%$), whereas PushT shows no statistically significant planning gain and PushT backbone $3072$ drops by $5.0$ points relative to native cost at $1\%$ budget. Better global pairwise distance ordering does not automatically equal higher closed-loop planning success. Moreover, planning experiments were conducted under fixed official SADL CEM hyperparameters (horizon $5$, goal offset $25$ frames, variance scale $1.0$), a $400$-segment starting pool of $26$-frame segments, and one fixed student training seed ($11$); changing horizon, goal offset, planner temperature co-scaling, or task criteria beyond positions may alter numerical magnitudes.

\section{Conclusion}
We studied post-hoc calibration of JEPA latent distance geometry after statistical anti-collapse when only a few physical labels are available, and proposed and validated internal relation source construction: freeze the pretrained encoder, train internal nonlinear relation teachers on ground-truth physical distances of a small set of labeled pairs, propagate physical distance structure to dense unlabeled training pairs, and distill this relation field with ground-truth anchoring into a linear residual metric map. Under one fixed hyperparameter setting, this simple procedure consistently outperforms pure labeled supervision on the main backbone at low label budgets and outperforms both external-source mean distillation and external consensus filtering across budgets (with positive mean margins across all 15 cross-backbone combinations). On the main backbone, compared in the same batch with a three-level pure-supervision regularization grid, it achieves a strictly higher mean than the grid best in four of five dataset--budget combinations (paired-significant on PushT $2\%$ and $5\%$) and ties the grid best on TwoRoom $1\%$. Formal derivations and experiments jointly show that internal source construction expands supervision constraints from the anchor spanned subspace to full-space unlabeled displacement directions; linear metric students project teacher predictions onto a global Mahalanobis family and filter out non-metric residuals of per-pair nonlinear extrapolation, explaining why students far exceed teacher direct test correlation; and how strongly linear student capacity suppresses teacher pseudo-label noise depends on teacher pool fidelity. Controlled ablations further show that DiPat-style quartile consensus filtering and iterative feedback bring no extra marginal benefit on top of clean internal source construction---zero-mean regression residuals largely cancel in squared loss, and continuous self-labeling feedback contracts to a function fixed point. Replication across three independent pretrained backbone seeds ($3072$, $3073$, $3074$) confirms the robust advantage over external-source templates and consensus filtering and the cross-seed generality of ``linear student surpassing nonlinear teacher direct test'', while clarifying that relative to strongly regularized pure supervision the gains concentrate in very low budgets and TwoRoom positional alignment under default regularization. Finally, official-protocol CEM closed-loop planning marks the last link in the transfer chain: calibrated Mahalanobis costs raise TwoRoom success rates from about $95\%$ to above $99\%$ robustly (and independently of variance standardization), whereas on PushT, where block orientation is unsupervised and contact dynamics are sensitive, improved positional distance ordering does not automatically raise planning success. Together, these results offer a simple, reproducible route to post-hoc JEPA geometry calibration and delineate concrete conditions for multi-mode consistency mechanisms and for transferring geometric improvements into closed-loop control.

\appendix

\section{Supplementary Statistical Tables and Reproducibility Details}
\label{app:repro}

\subsection{Full regularization grid for pure supervision}
Table~\ref{tab:app_reg_none} reports pure ground-truth supervision at $\lambda_{\mathrm{reg}}\in\{0.05,\,0.5,\,5.0\}$ run in the same batch with shared label masks as our method. Pure supervision is quite sensitive to regularization strength: on TwoRoom $1\%$, mean $\rho_{\mathrm{pair}}$ rises from $0.2772\pm0.122$ at $\lambda_{\mathrm{reg}}=0.05$ to $0.3992\pm0.062$ at $\lambda_{\mathrm{reg}}=5.0$, accompanied by an increase in effective rank from $5.07$ to $12.77$ (Table~\ref{tab:geom_aux}). Let paired differences be ``internal relation source construction minus pure supervision'' (paired $t$-test, $n=10$). At $\lambda_{\mathrm{reg}}=0.5$, PushT differences are $+0.0290$, $+0.0412$, and $+0.0340$ ($t=2.29,\,7.76,\,5.66$; $p=0.048$, $2.8\times10^{-5}$, $0.0003$), and TwoRoom differences are $+0.0366$ ($t=1.49$, $p=0.17$) and $+0.0079$ ($t=2.38$, $p=0.041$). At $\lambda_{\mathrm{reg}}=5.0$, PushT differences are $+0.0151$, $+0.0234$, and $+0.0183$ ($t=1.86,\,3.78,\,3.37$; $p=0.096$, $0.004$, $0.008$), and TwoRoom differences are $-0.0085$ ($t=-0.30$, $p=0.77$) and $+0.0468$ ($t=9.89$, $p=3.9\times10^{-6}$). Without per-budget regularization tuning, internal source construction achieves a mean higher than the best of the three fixed regularization levels in four of the five combinations.

\begin{table}[t]
\centering
\caption{Full regularization grid of pure supervision $\lambda_{\mathrm{reg}}\in\{0.05,\,0.5,\,5.0\}$ versus internal relation source (10 seeds in one batch with shared label masks; mean $\pm$ sample standard deviation). Bold marks the highest mean among the four fixed-hyperparameter conditions in each column; paired differences, $t$ statistics, and $p$-values relative to internal relation source are given in the appendix text.}
\label{tab:app_reg_none}
\resizebox{\textwidth}{!}{%
\small
\setlength{\tabcolsep}{3.2pt}
\begin{tabular}{lccccc}
\toprule
Method ($\lambda_{\mathrm{reg}}$) & \multicolumn{3}{c}{PushT label budget} & \multicolumn{2}{c}{TwoRoom label budget} \\
\cmidrule(lr){2-4}\cmidrule(lr){5-6}
 & 1\% & 2\% & 5\% & 1\% & 5\% \\
\midrule
Pure supervision ($\lambda_{\mathrm{reg}}=0.05$) & 0.7575\,$\pm$\,0.038 & 0.7946\,$\pm$\,0.024 & 0.8259\,$\pm$\,0.021 & 0.2772\,$\pm$\,0.122 & 0.5953\,$\pm$\,0.010 \\
Pure supervision ($\lambda_{\mathrm{reg}}=0.5$) & 0.7808\,$\pm$\,0.039 & 0.7880\,$\pm$\,0.023 & 0.8068\,$\pm$\,0.015 & 0.3541\,$\pm$\,0.083 & 0.5897\,$\pm$\,0.012 \\
Pure supervision ($\lambda_{\mathrm{reg}}=5.0$) & 0.7947\,$\pm$\,0.026 & 0.8057\,$\pm$\,0.023 & 0.8225\,$\pm$\,0.014 & \best{0.3992\,$\pm$\,0.062} & 0.5508\,$\pm$\,0.016 \\
Internal relation source ($\lambda_{\mathrm{reg}}=0.05$) & \best{0.8098\,$\pm$\,0.031} & \best{0.8292\,$\pm$\,0.031} & \best{0.8408\,$\pm$\,0.008} & 0.3907\,$\pm$\,0.102 & \best{0.5975\,$\pm$\,0.012} \\
\bottomrule
\end{tabular}
}%
\end{table}

\subsection{Network architecture and reproduction configuration}
We list the hyperparameters and data protocol supporting all experiments in the paper so that results can be reproduced independently.
\begin{itemize}
    \item \textbf{Feature extraction and standardization:} Pretrained encoders use the LeWM four-task configuration with feature dimension $d=192$. Backbone feature means and standard deviations are estimated only on the training frames, and $10^{-6}$ is added to standard deviations for per-dimension standardization. External-source baseline encoders for the target backbone $3073$ are pretrained LeWM seeds $3072$ and $3074$; in cross-backbone validation, external sources are always the two seeds other than the target backbone.
    \item \textbf{Internal two-mode teacher architecture:} Standardized features are rotated by a $192\times192$ orthogonal matrix $\boldsymbol{Q}$ obtained from QR decomposition of a Gaussian matrix with seed $88000+s$ and standardized column-wise to obtain $\boldsymbol{s}_i$, split into two complementary $96$-dimensional half-spaces. Mode $v\in\{0,1\}$ reads only half-space $v$; pairwise inputs concatenate the sum vector, the absolute-difference vector ($192$ dimensions in total), and a two-dimensional one-hot mode marker $\boldsymbol{e}_v\in\mathbb{R}^2$ (input dimension $194$). The forward layer sequence is a mode-specific $\mathrm{Linear}(194,256)$, GELU, a shared trunk $\mathrm{Linear}(256,256)$, GELU, and a mode-specific $\mathrm{Linear}(256,1)$ (matching Eq.~\eqref{eq:teacher_fwd}; all linear layers have biases, about $232{,}000$ parameters). Teachers are pretrained for $150$ epochs (AdamW, learning rate $3\times10^{-3}$, weight decay $0$), alternating mode $0$ on even epochs and mode $1$ on odd epochs. The labeled candidate pool contains $4{,}096$ pre-sampled labeled pairs (sampling seed $300000+s$), with $2{,}048$ pairs drawn per epoch for batch-standardized squared error.
    \item \textbf{Label masks and pool-pair sampling:} Label masks are drawn by independent Bernoulli sampling over the $3{,}600$ training frames from a fixed random generator (seed $10000+s$ for $s=11,\dots,20$). Unlabeled pool candidate pairs are drawn with replacement from unlabeled training frame indices by an independent generator (seed $50000+s$), $32{,}768$ pairs per pool with self-pairs ($i=j$) removed. Ground-truth physical distances are Euclidean distances after standardizing physical coordinates by training-set means and standard deviations.
    \item \textbf{Student distillation and regularization:} The student is an identity-initialized residual map $Z=X(I+W)$ with $W$ initialized to zero, trained for $200$ epochs with AdamW at learning rate $0.02$ and weight decay $0$. The relation loss standardizes both predicted and target distances within each batch ($z$-score with standard deviation plus $10^{-8}$) and takes mean squared error, with weights $w_{\mathrm{sup}}=1$ and $w_{\mathrm{pool}}=1$ ($w_{\mathrm{sup}}=0$ for pure pseudo-label distillation). The Frobenius penalty is $\lambda_{\mathrm{reg}}\|W\|_F^2/d$ with default $\lambda_{\mathrm{reg}}=0.05$. To align random streams exactly for paired tests, all conditions instantiate identical modules and consume random numbers in identical order at initialization, ensuring that labeled-batch sampling sequences match per training seed. External-source distances are first standardized on $20{,}000$ training calibration pairs, and quartile thresholds are $\{-0.6745,\,0,\,0.6745\}$.
    \item \textbf{Capacity and single-teacher ablation configurations:} The single-relation teacher reads the full $192$-dimensional symmetric concatenated pair input (dimension $384$) without half-space splitting, with parameter count comparable to the two-mode teacher (about $230{,}000$). Nonlinear MLP students are residual networks with hidden width $256$, GELU activation, and zero-initialized output layer, compared at learning rates $5\times10^{-3}$ and $2\times10^{-2}$.
    \item \textbf{Compute and runtime:} All experiments ran on NVIDIA A100 (80GB) GPUs. Training one student condition for $200$ epochs takes roughly $1$--$3$ seconds; training the two-mode teachers and caching full-pool pseudo-distances takes tens of seconds; a full 10-seed multi-condition batch at one label budget finishes on the order of minutes.
\end{itemize}
\noindent\textbf{Code availability:} Implementation and evaluation scripts are available at \url{https://github.com/alueas42-oss/jepa-relation-geometry}.

\end{document}